\documentclass[10pt,twocolumn,letterpaper]{article}

\usepackage[pagenumbers]{cvpr}
\makeatletter
\renewcommand\paragraph{\@startsection{paragraph}{4}{\z@}{1.5ex \@plus .5ex \@minus .2ex}{-1em}{\normalfont\normalsize\bfseries}}
\makeatother

\usepackage[utf8]{inputenc}
\usepackage{amsmath, amssymb, amsfonts}
\usepackage{bm}
\usepackage{tikz}
\usepackage{scalerel}
\usepackage{algorithm}
\usepackage{algpseudocode}
\usepackage[normalem]{ulem}
\usepackage{multirow}
\usepackage{tabularx}
\usepackage{placeins}

\newcommand{\suppcite}[1]{~\cite{#1}}
\newcommand{\ours}{PhysCoder}

\usepackage{xcolor}
\usepackage{fancyvrb}
\newcommand{\hlbox}[2]{{\setlength{\fboxsep}{0pt}\colorbox{#1}{\strut #2}}}
\newcommand{\hlA}[1]{\hlbox{SkyBlue!45}{#1}}
\newcommand{\hlB}[1]{\hlbox{Orange!45}{#1}}
\newcommand{\hlC}[1]{\hlbox{LimeGreen!40}{#1}}

\definecolor{s_green}{RGB}{0,128,0}
\definecolor{red_highlight}{RGB}{204,0,0}

\usetikzlibrary{arrows.meta, positioning, fit, backgrounds, shapes.geometric, calc}

\definecolor{linkblue}{rgb}{0.21,0.49,0.74}
\usepackage[pagebackref,breaklinks,colorlinks,allcolors=linkblue]{hyperref}

\title{\ours: Monocular Video-to-Simulation via Agentic Algorithm Discovery}

\author{
David Fox$^{1,*}$ \qquad Kevin Qinghong Lin$^{2}$ \qquad Raul Santos-Rodriguez$^{3,4,1}$\\
Mauro Comi$^{1}$ \qquad Philip Torr$^{2}$ \qquad Mengyue Yang$^{1}$\\[6pt]
$^{1}$University of Bristol \qquad $^{2}$University of Oxford \qquad $^{3}$University of Valencia
\\ \qquad $^{4}$Valencian Foundation for Excellence in Research\\[2pt]
{\small $^{*}$Corresponding author: {\tt david.k.fox@bristol.ac.uk}}\\
{\small Project page: \url{https://davidfox-66.github.io/PhysCoder}}
}

\begin{document}

\crefname{section}{Section}{Sections}
\Crefname{section}{Section}{Sections}
\crefname{subsection}{Section}{Sections}
\Crefname{subsection}{Section}{Sections}
\crefname{appendix}{Appendix}{Appendices}
\Crefname{appendix}{Appendix}{Appendices}

\twocolumn[{%
\renewcommand\twocolumn[1][]{#1}%
\maketitle
\begin{center}
\centering
\captionsetup{type=figure}
\vspace{-1em}
\includegraphics[width=\textwidth]{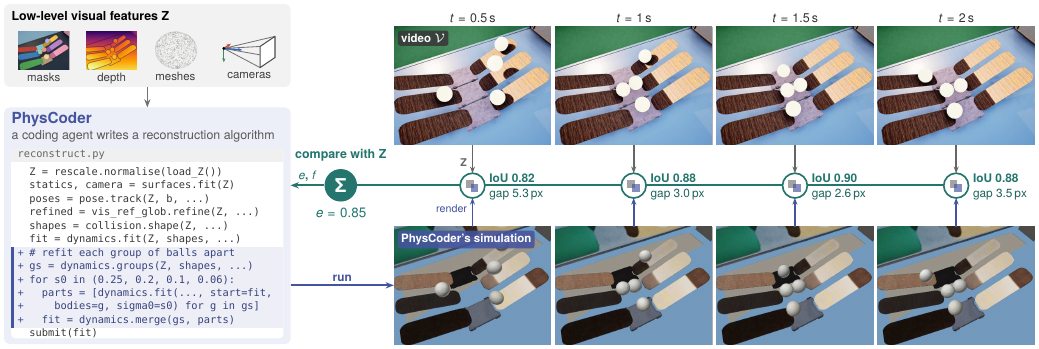}
\captionof{figure}{\textbf{\ours{} converts a monocular video into a physics simulation by refining a reconstruction algorithm for that video.} A coding agent edits the algorithm, runs it, and compares the simulation with the video's low-level features (top: video; bottom: simulation; middle: per-frame comparison, summed into the score $e$). Here, the agent refits the dynamics of each group of interacting balls on its own before jointly refining them, in a coarse to fine approach.}
\label{fig:teaser}
\end{center}%
\vspace{-0.5em}
}]

\begin{abstract}
Converting real monocular videos into physically grounded simulations offers a scalable way to create realistic environments for physical AI. 
The task is challenging, requiring the estimation of interdependent geometry, object poses, camera parameters and latent physical properties across scenes with diverse objects, occlusions and camera motion. 
Hand-designed pipelines are numerically precise but fail to generalise across scenes, whereas agentic approaches can flexibly adapt to individual videos but struggle to set numerical scene values directly, limiting their precision.
We propose \textbf{\emph{\ours}}, a learnable agent that casts video-to-simulation as the iterative refinement of a reconstruction algorithm by an off-the-shelf coding agent.
\ours~features two key innovations:
\textbf{(i) Search over algorithms} 
(rather than scene parameters), where instead of guessing scene parameters directly, the agent reconfigures, composes and writes numerical methods that fit all scene values to low-level visual features (depth maps and cameras, with the masks and meshes of objects and surfaces); and
\textbf{(ii) Numerical feedback}, which compares rendered simulations with these features for every object and frame alongside step-level diagnostics, enabling the agent to identify reconstruction errors and refine the corresponding numerical algorithms without relying on a VLM to perceive subtle visual differences.
On a new testbed of 100 synthetic rigid-body videos from CLEVRER, Physion++ and PhysInOne, covering multi-object collisions, motion-revealed physical properties and diverse everyday scenes, \ours~outperforms both its hand-designed initial algorithm and an agent that sets scene values directly from the video, across all evaluated metrics, reducing position error by 42\% and object-scale error by 10\% relative to the former, and by $2.6\times$ and $2.9\times$ relative to the latter.
Code is available at \mbox{\url{https://github.com/davidfox-66/PhysCoder}}.
\end{abstract}

\section{Introduction}

\label{sec:intro}

Understanding the physical world from visual spatial observations requires more than reconstructing its appearance and geometry: it also requires capturing how objects move, interact, and evolve over time. 
Physics-based simulations provide an explicit and executable representation of such dynamics, enabling intelligent systems to learn and be evaluated through controlled physical interactions \citep{james2019sim}. 
By exposing the underlying physical states and parameters, these environments also support applications ranging from causal representation learning \citep{ahmed2020causalworld} and policy evaluation \citep{li2024evaluating} to spatial and physical reasoning in vision-language models \citep{prabhudesai2026solving}. 
However, constructing simulations that faithfully reproduce observed real-world scenes remains a largely manual process, requiring the reconstruction of scene geometry, object motion, and physical properties. This makes physically grounded simulation environments expensive to create and difficult to scale across diverse scenarios.

Automating the construction of physical simulations from real-world observations offers a promising way to overcome this bottleneck. Existing approaches have explored RGB-D \citep{heiden_inferring_2022}, multi-view \cite{wu_galileo_2015}, and monocular videos \cite{chen2026one}. Among these, monocular video is particularly attractive, since it requires no specialised hardware to capture and is widely available in large quantities online. We refer to this setting, a special case of real-to-sim, as monocular video-to-simulation. Automating this conversion is difficult for several reasons. (i) \textbf{Interdependent estimation.} Reconstructing a physically consistent scene requires estimating object geometry, motion, camera parameters, and physical properties, which are tightly coupled.
(ii) \textbf{Partial observability.} Important quantities such as mass, friction, and occluded geometry cannot be directly observed and must instead be inferred from incomplete visual evidence and physical interactions.
(iii) \textbf{Scene diversity.} Videos vary considerably in their objects, geometry, occlusions, and physical interactions, leading to different sources of ambiguity and numerical difficulty.

Recent advances in vision foundation models have made it possible to automate many components of this reconstruction process, including scene geometry and camera estimation \citep{wang2025vggt,lan2026stream3r}, mesh completion \citep{wu2025amodal3r}, object segmentation \citep{carion2026sam}, and pose tracking \citep{wen2024foundationpose}. Existing approaches differ in how they combine these components into a simulation. Hand-designed pipelines integrate pretrained models with numerical estimation and test-time optimisation \citep{heiden_probabilistic_2022,chen2026one}, fitting scene parameters accurately, but their estimation methods are chosen, ordered and configured in advance and cannot adapt to the challenges of individual videos. Agentic approaches, in contrast, combine the reasoning and coding abilities of VLMs with 3D reconstruction models such as SAM3D \citep{chen2026sam} to construct scenes directly in software such as Blender or physics simulators \citep{yin2026vision,agenticreal2sim}. While these agents adapt to each video, their numerical estimates rely on language-model proposals or predefined optimisation procedures, limiting the precision required for accurate simulation \citep{mazur2026agentstar,holt2025g}.

To combine the adaptability of agents with the precision of numerical optimisation, we present \textbf{\ours{}}, a framework for monocular video-to-simulation in which an off-the-shelf coding agent refines the reconstruction algorithm rather than directly proposing scene parameters. \ours{} couples two components in an iterative loop.
\textbf{(i) Search over algorithms.} The reconstruction algorithm is represented as a structured computation graph built from a library of editable numerical methods, which the agent can reconfigure, compose or rewrite. The numerical methods then fit all scene values to low-level visual features: depth maps and cameras, together with the masks and meshes of the objects and static surfaces. This separates \textit{high-level algorithm design}, performed by the agent, from \textit{precise numerical estimation}, performed by the methods.
\textbf{(ii) Numerical feedback.} Algorithm-level adaptation requires feedback that reveals not only whether a reconstruction is inaccurate, but also where the estimation process failed. \ours{} therefore simulates and renders each reconstructed scene and compares the result with the same visual features for every object and frame, while each step of the algorithm reports intermediate diagnostics. Guided by these signals, the agent identifies the step responsible for an error and revises it in the next iteration, with a persistent memory supporting the reuse of intermediate results. Our contributions are below.
\begin{itemize}
    \item We formulate monocular video-to-simulation as per-video reconstruction algorithm search, where a coding agent adapts the numerical procedures used to infer scene parameters, rather than directly proposing the scene itself.
    
    \item We introduce \ours{}, a framework that combines editable numerical methods with fine-grained numerical feedback, enabling an off-the-shelf coding agent to iteratively refine the algorithms that compute scene parameters, rather than directly modifying their values.
    
    \item We establish a benchmark of 100 synthetic rigid-body videos from existing datasets, and demonstrate the effectiveness of algorithm-level adaptation through comparisons with a fixed reconstruction pipeline and agents that directly construct simulation scenes.
\end{itemize}

\section{Related Work}
\label{sec:related}

\paragraph{3D and 4D reconstruction algorithms.} Early methods recover physical properties by fitting learned simulators or renderers to video~\citep{wu_galileo_2015,wu2017learning,jaques_physics-as-inverse-graphics_2020}, and Heiden et al.~\citep{heiden_inferring_2022} identify articulated rigid-body dynamics through a differentiable simulator and renderer. More recent pipelines build on pre-trained models. One Video One World~\citep{chen2026one} reconstructs geometry, camera and object poses with test-time optimisation, without connecting the result to a simulator. PhysMind~\citep{yang2026physmind} fits physical parameters to tracks from a fixed sequence of segmentation, mesh reconstruction and pose tracking, and $\Delta$ynamics~\citep{kao2026dynamics} fine-tunes a VLM to write a simulator configuration from optical flow, which CMA-ES~\citep{hansen2001completely} then refines. Each of these approaches fixes its procedure in advance and applies it in the same way to every video. In contrast, our method uses a coding agent to adaptively build reconstruction algorithms for individual videos.

\paragraph{Agentic 3D and 4D reconstruction.} Language-model agents instead adapt to each input, typically by writing the scene as a program and revising it from rendered results. Following early agents that generate Blender scenes from text~\citep{hu2024scenecraft,lu2025ll3m,huang2024blenderalchemy}, VIGA~\citep{yin2026vision} reconstructs scenes from images through a write--render--compare loop, while Thinking in Blender~\citep{he2026thinking} uses a staged workflow, and CADSmith~\citep{barkley2026cadsmith} checks generated CAD code against exact geometric measurements. From video, Agentic Real2Sim~\citep{agenticreal2sim} converts robot episodes into MuJoCo~\citep{todorov2012mujoco} scenes with a fixed sequence of agents, while Vid2Sid~\citep{qiu2026vid2sid} and LLMPhy~\citep{cherian2024llmphy} have a language model propose physical parameters, guided respectively by a VLM's comparison of simulated and real videos and by trajectory error. Code as Worlds~\citep{wang2026codeasworlds} revises executable worlds against depth, masks and tracks. In all of these, the program's numbers are the scene's numbers, whereas \ours{} writes algorithms that compute the scene from observations of the video.

\paragraph{Agents with optimisation tools.} Some agents pair a language model's semantic reasoning with numerical optimisers. The Scientific Generative Agent~\citep{ma2024llm} fits the parameters of constitutive laws it writes as code with a differentiable simulator, G-Sim~\citep{holt2025g} calibrates simulators proposed by a language model with gradient-free optimisation and simulation-based inference, and AgentSTAR~\citep{mazur2026agentstar} has a VLM bound the search regions of a pose optimiser. These agents apply fixed optimisation strategies, whereas \ours{} builds a complete reconstruction algorithm for each video.

\paragraph{Agentic algorithm search.} Language model agents also search over programs guided by numerical rewards. FunSearch~\citep{romera2024funsearch} and AlphaEvolve~\citep{novikov2025alphaevolve} evolve programs scored by an automatic evaluator, and autoresearch~\citep{karpathy2026autoresearch} applies this loop to a language model's training code, as our implementation does. Other agents compose pipelines of models or tools for each task~\citep{jiang2025aide,trirat2024automlagent}. We apply this formulation to monocular video-to-simulation, where the agent composes, configures and writes numerical methods to build a reconstruction algorithm for each video.

\section{Task definition}
Reconstructing physically grounded simulations from monocular videos requires estimating interdependent scene and physical parameters under incomplete observations and diverse scene dynamics. We formulate this task as an inverse reconstruction problem that relates scene parameters to the observed video through simulation and rendering. To address the difficulty of jointly estimating these parameters with a fixed numerical procedure, we further formulate reconstruction as a search over algorithms that can adapt their estimation strategies to individual videos.
\label{sec:setup}

\begin{figure*}[t]
\centering
\includegraphics[width=\textwidth]{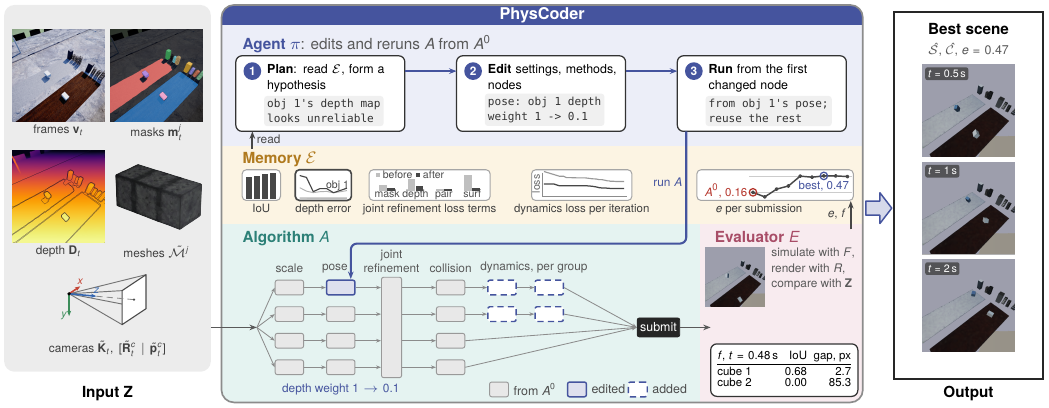}
\caption{\textbf{\ours{} refines a reconstruction algorithm by planning, editing and running it.} The algorithm $A$ is a graph of library methods applied to $\mathbf{Z}$ (grey: as in $A^0$; blue: edited; dashed: added), and the memory $\mathcal{E}$ stores node diagnostics and submission feedback. Here, a high depth error for object 1 leads the agent to lower its depth weight and rerun from its pose node, reusing the other results.}
\label{fig:loop}
\end{figure*}

\paragraph{Monocular video-to-simulation.}
Given a monocular video $\mathcal{V} = \{\mathbf{v}_t\}_{t \in \mathcal{T}_{\text{obs}}}$, our goal is to reconstruct a physical scene $\mathcal{S}$ and camera parameters $\mathcal{C}$, such that a given rigid-body simulator $F$ and renderer $R$ reproduce the observed video. The scene $\mathcal{S} = (\mathcal{B}, \mathcal{G}, \mathbf{x}_0, \boldsymbol{\beta})$ consists of a set of rigid bodies $\mathcal{B}$, each characterised by its geometry, scale, and physical properties such as mass and friction, and a set of static surfaces $\mathcal{G}$, such as floors and platforms, with their geometry and material properties. It also includes the bodies' initial states $\mathbf{x}_0$ and global simulation parameters $\boldsymbol{\beta}$, such as gravity.
The camera $\mathcal{C} = \{\mathbf{K}_t, [\mathbf{R}^c_t \mid \mathbf{p}^c_t]\}_{t \in \mathcal{T}_{\text{obs}}}$ consists of intrinsics and extrinsics for each frame. The simulator advances the bodies from their initial states, giving $\mathbf{x}_t = F(\mathbf{x}_0;\, \mathcal{B}, \mathcal{G}, \boldsymbol{\beta}, t)$, and the renderer draws the scene in that state from the camera's viewpoint at time $t$, giving predicted frames defined below
\begin{equation*}
    \hat{\mathbf{v}}_t(\mathcal{S}, \mathcal{C}) = R\big(\mathcal{B}, \mathcal{G}, \mathbf{x}_t;\, \mathbf{K}_t, [\mathbf{R}^c_t \mid \mathbf{p}^c_t]\big), \qquad t \in \mathcal{T}_{\text{obs}}.
\end{equation*}
\Cref{app:scene} describes the scene, camera, simulator and renderer in detail. Our goal is to find the reconstruction which best explains the video under a per-frame loss $L$,
\begin{equation}
    \hat{\mathcal{S}}, \hat{\mathcal{C}} = \operatorname*{arg\,min}_{\mathcal{S}, \mathcal{C}} \sum_{t \in \mathcal{T}_{\text{obs}}} L\big(\mathbf{v}_t, \hat{\mathbf{v}}_t(\mathcal{S}, \mathcal{C})\big).
    \label{eq:problem}
\end{equation}

\paragraph{Reconstruction algorithm search.}
Solving \eqref{eq:problem} by optimising over all components simultaneously is intractable: a scene mixes discrete components, such as the number and identity of the objects, with thousands of continuous ones, such as their geometry, poses and materials, while contact makes the objective poorly suited to gradients, even with differentiable simulators \citep{antonova2023rethinking}. Luckily, the problem has a hierarchical structure that splits it into smaller sub-problems. For example, an object's scale can be estimated from a single frame, its pose in each frame once its scale is known, and its initial state and materials through the simulator once its geometry and trajectory are fixed, while objects that do not interact can be handled separately. Approaches to this task therefore take the form of modular reconstruction algorithms $A$~\citep{chen2026one,heiden_inferring_2022}, which map low-level visual features $\mathbf{Z}$ extracted from the video, such as depth maps, cameras, segmentation masks and object meshes, to a reconstruction $(\hat{\mathcal{S}}, \hat{\mathcal{C}}) = A(\mathbf{Z})$ by combining methods that each solve one sub-problem through estimation or test-time optimisation.

We therefore choose the algorithm separately for each video, by restating \eqref{eq:problem} as a search over a space of reconstruction algorithms $\tilde{\mathcal{A}}$,%
\begin{equation}
    A^\star = \operatorname*{arg\,min}_{A \in \tilde{\mathcal{A}}} \sum_{t \in \mathcal{T}_{\text{obs}}} L\big(\mathbf{v}_t, \hat{\mathbf{v}}_t(A(\mathbf{Z}))\big).
    \label{eq:alg-search}
\end{equation}

\section{\ours{}}
\label{sec:v2s-agent}

\ours{} is a coding agent that solves Equation \eqref{eq:alg-search} for a single video. It takes the video $\mathcal{V}$ and the low-level visual features $\mathbf{Z}$ extracted from it, and returns a reconstruction $(\hat{\mathcal{S}}, \hat{\mathcal{C}})$ from an algorithm it has refined for that video, with every value of the scene set by a method fitted to $\mathbf{Z}$ rather than by the language model.

To support this search, we build a harness framework around a general-purpose coding agent $\pi$, consisting of four core components: (i) \textbf{a library of numerical methods} $\mathcal{A}$ for the sub-problems of \cref{sec:setup}, which the agent may edit or extend (\cref{sec:library}); (ii) \textbf{a structured representation} of reconstruction algorithms as computation graphs whose nodes apply these methods (\cref{sec:graph}); (iii) \textbf{fine-grained numerical feedback} $E$, which compares a simulated and rendered reconstruction with $\mathbf{Z}$ for each object in each frame (\cref{sec:feedback}); and (iv) \textbf{memory} $\mathcal{E}$, kept by the harness, of every node's outputs and diagnostics and every submission's feedback (\cref{sec:memory}). The agent works with these in a loop of planning, editing and running, starting from a simple, general-purpose algorithm $A^0$ (\cref{sec:v2s-loop}).

\paragraph{Low-level visual features.}
\label{sec:low-level}
The agent is given low-level visual features of the video, computed in advance,
\begin{equation}
    \mathbf{Z} = \Big( \big\{\tilde{\mathcal{M}}^j, \mathbf{m}^j\big\}_{j \in \mathcal{B} \cup \mathcal{G}},\, \big\{\mathbf{D}_t,\, \tilde{\mathbf{K}}_t,\, [\tilde{\mathbf{R}}^c_t \mid \tilde{\mathbf{p}}^c_t]\big\}_{t \in \mathcal{T}_{\text{obs}}} \Big).
    \label{eq:low-level}
\end{equation}
It gives each rigid body and static surface $j \in \mathcal{B} \cup \mathcal{G}$ a binary mask $\mathbf{m}^j_t \in \{0,1\}^{H \times W}$ in each frame and an unscaled mesh $\tilde{\mathcal{M}}^j$, and each frame a depth map $\mathbf{D}_t \in \mathbb{R}_{>0}^{H \times W}$ and a camera estimate $\tilde{\mathcal{C}}$. These can be estimated by pre-trained vision models \citep{carion2026sam,wang2025vggt,lan2026stream3r,wu2025amodal3r}; \cref{sec:experiments} describes the sources we use.

\subsection{Library of methods}
\label{sec:library}

Each method $A_i \in \mathcal{A}$ solves a sub-problem. It reads inputs $\mathbf{Z}^{\text{in}}_i$, drawn from $\mathbf{Z}$ and the outputs of other methods, and returns outputs and diagnostics,
\begin{equation*}
    (\mathbf{Z}^{\text{out}}_i, \mathcal{D}_i) = A_i\big(\mathbf{Z}^{\text{in}}_i;\, \phi_i\big),
\end{equation*}
with hyperparameters $\phi_i$. The diagnostics, such as the convergence of a loss curve or a fit quality metric, help locate weak points in the algorithm. Our initial library covers the sub-problems below, detailed in \cref{app:pipeline}.

\paragraph{Static surfaces.} Fits planar patches $\mathcal{H}^j$ to the depth points inside the masks of each static surface $j \in \mathcal{G}$; the ground fixes the world frame.

\paragraph{Object scale and pose.} Estimates each object's isotropic scale $\tilde{s}^i$ and its pose at an anchor frame from its mesh $\tilde{\mathcal{M}}^i$, minimising with CMA-ES a pixel loss $\mathcal{L}_{\text{pix}}$ on its mask and depth \citep{tremblay2023diffdope}, and then tracks its pose $(\tilde{\mathbf{p}}^i_t, \tilde{\mathbf{q}}^i_t)$ outward to every frame $t \in \mathcal{T}^i_{\text{vis}}$ where it is seen.

\paragraph{Joint visual refinement.} Refines all poses, scales and camera jointly, by gradient descent through a differentiable renderer~\citep{laine2020modular} that accounts for objects occluding one another.

\paragraph{Pose extrapolation.} Estimates each body's pose in the frames $\mathcal{T}^i_{\text{occ}}$ where it is hidden or out of view.

\paragraph{Collision geometry.} Estimates the geometry $\mathcal{M}^i_{\text{col}}$ with which the simulator collides each body: either a primitive (a sphere, cube or cylinder) or a convex decomposition of its mesh \citep{wei2022coacd}.

\paragraph{Gravity and scale.} Estimates the direction of gravity $\hat{\mathbf{g}} \in \mathbb{S}^2$, by default the ground's normal, and, since the scale of $\mathbf{Z}$ is unknown, the scene's metric scale from objects falling freely in the masks; the scene is then rescaled to metres.

\paragraph{Dynamics.} Estimates the bodies' initial states $\mathbf{x}^i_0$ and the material parameters by single shooting: CMA-ES simulates each candidate from $t = 0$ with $F$, renders it with $R$, and minimises $\mathcal{L}_{\text{pix}}$ plus a distance to the refined poses.

\subsection{Structured representation of reconstruction algorithms}
\label{sec:graph}

\begin{figure*}[t]
\centering
\includegraphics[width=\textwidth]{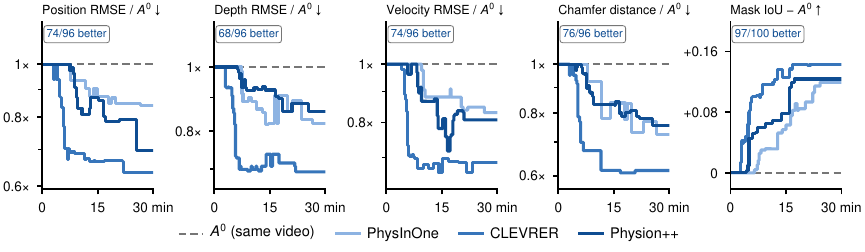}
\caption{\textbf{Over a session, \ours{} improves on $A^0$ on most videos, and most in 3D on CLEVRER.} The best-scoring submission so far at each minute, against $A^0$ on the same video: errors as a ratio (logarithmic axes, below 1 is better), mask IoU as a difference. Lines are medians per dataset; each panel counts the videos on which the returned result outperforms $A^0$.}
\label{fig:anytime}
\end{figure*}

We represent a reconstruction algorithm $A$ as a directed acyclic graph (\cref{fig:loop}), in which each node $n$ applies a method $A_{i(n)} \in \mathcal{A}$, with hyperparameters $\phi_n$, to the outputs of its parents $\mathrm{pa}(n)$,
\begin{equation*}
    (\mathbf{Z}_n, \mathcal{D}_n) = A_{i(n)}\big(\{\mathbf{Z}_m\}_{m \in \mathrm{pa}(n)};\, \phi_n\big).
\end{equation*}
The graph ends in a submission node, which assembles $(\hat{\mathcal{S}}, \hat{\mathcal{C}})$ and passes it to the evaluator $E$. The set of such graphs is the space of algorithms $\tilde{\mathcal{A}}$ searched by the agent. In our implementation, the graph is a Python program in which each node is a function call.

\subsection{Fine-grained numerical feedback}
\label{sec:feedback}

The evaluation $E$ simulates a proposed reconstruction with $F$, renders it with $R$ and compares the result with $\mathbf{Z}$,
\begin{equation*}
    E(\hat{\mathcal{S}}, \hat{\mathcal{C}}) = (e, f), \qquad f \in \mathbb{R}^{|\mathcal{B} \cup \mathcal{G}| \times |\mathcal{T}_{\text{obs}}| \times d_f}.
\end{equation*}
For each object in each frame, moving or static, $f$ records $d_f$ metrics: the mask IoU, the centroids and bounding boxes of the rendered and observed masks, the depth error, interpenetration with other objects, and the object's lowest point above the ground. These show which object departs from the video, when, and how; for example, the gap between centroids gives the direction of an error even when the masks do not overlap. The score $e$ is the mean mask IoU in the frames where an object is observed or rendered, taken over the moving objects and over the static ones and weighted equally, a proxy for the objective of \eqref{eq:alg-search} built from $\mathbf{Z}$. Because the feedback is numerical, the agent doesn't need to rely on a VLM to perceive small differences between rendered and input images.

\subsection{Memory}
\label{sec:memory}

The harness keeps a memory of the optimisation,
\begin{equation*}
    \mathcal{E} = \big\{\mathcal{V}, \mathbf{Z}\big\} \cup \big\{(\mathbf{Z}_n, \mathcal{D}_n)\big\}_{n} \cup \big\{(A_k, e_k, f_k)\big\}_{k},
\end{equation*}
holding the outputs and diagnostics of every node that has run, and the algorithm and feedback of every submission $k$. The memory serves two purposes. When the algorithm is run again, a node whose method, hyperparameters and inputs are unchanged reuses its stored outputs, so an edit recomputes only the nodes it affects. The agent can also read any node's outputs and diagnostics from any run, and compare submissions, to find where in the algorithm a problem arises, without carrying intermediate results in its context.

\subsection{The agent loop}
\label{sec:v2s-loop}

\paragraph{Initialisation.} The session starts from the initial algorithm $A^0$, which applies the methods of \cref{sec:library} in turn. It first fits the static surfaces. Then it estimates the scale and pose of each object. These estimates are refined jointly across all objects, after which each object's missing poses are extrapolated and its collision geometry is estimated. Finally, once gravity and the scene's scale have been found, a single fit recovers the dynamics of all objects jointly (\cref{app:pipeline}). Starting from a complete algorithm lets the agent begin with the precision of a hand-designed pipeline, and spend its effort where a particular video departs from it. The harness runs and submits $A^0$ before the agent acts, so that $\mathcal{E}$ already holds its nodes' outputs and its feedback.

\paragraph{Policy.} The agent is given instructions describing the task and its rules, a documented interface to $F$, $R$, $E$ and $\mathbf{Z}$ for writing new methods, and a recommended workflow. At each step $t$, it reasons over these instructions and its earlier actions and observations, and takes an action.

\begin{figure}[t]
\centering
\includegraphics[width=\linewidth]{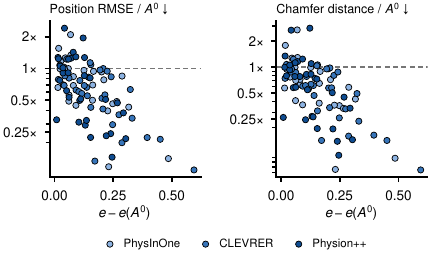}
\caption{\textbf{The gain in score predicts the gain in 3D accuracy on every dataset.} One dot per evaluation video: the gain in $e$ from $A^0$ to the returned submission, against the ratio of position RMSE (left) and Chamfer distance (right) to $A^0$'s. Spearman's $\rho$ is $-0.56$ to $-0.62$ for every dataset and metric.}
\label{fig:proxy}
\end{figure}

\paragraph{Actions.} The agent can take any standard coding-agent action, such as running shell commands, reading and editing files, or viewing images. Our harness adds two actions on the algorithm, \textsc{Edit} and \textsc{Run}. \textsc{Edit} changes the algorithm, $A_{t+1} = \textsc{Edit}(A_t)$, by changing a node's hyperparameters, rewriting or adding a method, or adding or removing nodes. \textsc{Run} executes it up to a chosen node $n$,
\begin{equation*}
    (o_t, \mathcal{E}_{t+1}) = \textsc{Run}(A_t, n;\, \mathcal{E}_t),
\end{equation*}
recomputing only the nodes that have changed, or that depend on one that has. A short summary $o_t$ joins the agent's context, while the full results are stored in $\mathcal{E}_{t+1}$. If $n$ is the submission node, $E$ scores the reconstruction, which is kept as a submission. $F$, $R$ and $E$ are fixed, and the instructions require every value of the final reconstruction to come from a node that fits it to $\mathbf{Z}$, which keeps the search one over algorithms rather than scenes.

\paragraph{Suggested workflow and termination.} The instructions recommend, without enforcing, a cycle of planning (analysing $A$, its outputs, diagnostics and score, and hypothesising an improvement), editing $A$ accordingly, and running it to check the result, checking each node's outputs before those that depend on it. The session ends when the agent stops or a wall-clock limit $T$ is reached, and returns the highest-scoring submission, which therefore never scores below $A^0$ under $e$.

\section{Experiments}
\label{sec:experiments}

\begin{table}[t]
\centering
\footnotesize
\resizebox{\linewidth}{!}{\begin{tabular}{@{}l@{\hspace{4pt}}c@{\hspace{4pt}}c@{\hspace{4pt}}c@{\hspace{4pt}}c@{\hspace{4pt}}c@{\hspace{4pt}}c@{\hspace{4pt}}c@{}}
\toprule
 & \multicolumn{5}{c}{Single objects, 3D} & \multicolumn{1}{c}{Pairs} & \multicolumn{1}{c}{2D} \\
\cmidrule(lr){2-6} \cmidrule(lr){7-7} \cmidrule(lr){8-8}
Method & Pos. $\downarrow$ & Depth $\downarrow$ & Vel. $\downarrow$ & Scale $\downarrow$ & Chamfer $\downarrow$ & Coll.\ F1 $\uparrow$ & Mask IoU $\uparrow$ \\
\midrule
$A^0$, run once & 1.72 & 0.78 & 2.65 & 0.119 & 1.13 & 0.50 & 0.44 \\
Video-only agent & 2.60 & 1.10 & 2.50 & 0.313 & 1.94 & 0.50 & 0.22 \\
\ours{} & \textbf{0.99} & \textbf{0.50} & \textbf{1.76} & \textbf{0.107} & \textbf{0.56} & \textbf{0.67} & \textbf{0.62} \\
\bottomrule
\end{tabular}
}
\caption{\textbf{\ours{} improves on $A^0$ in every metric.} Medians over the 100 evaluation videos ($A^0$ found no result on three); best in bold. Errors are in object sizes (per second for velocity) and scale is a relative error. \Cref{app:results} breaks the results down by dataset.}
\label{tab:baselines}
\end{table}

\begin{figure*}[t]
\centering
\includegraphics[width=\textwidth]{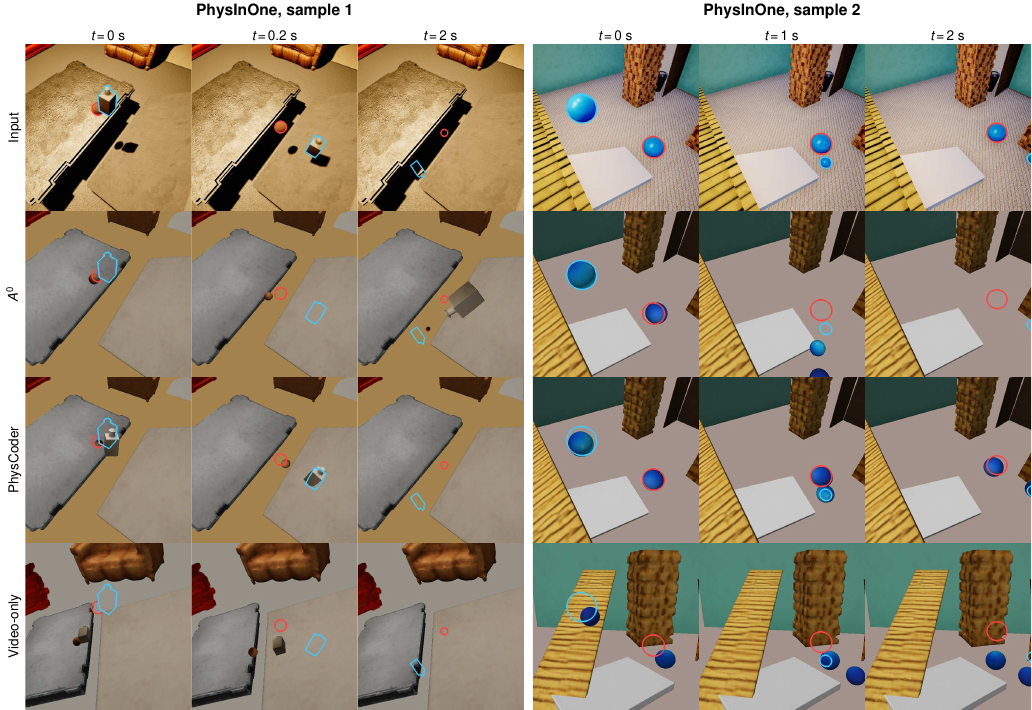}
\caption{\textbf{\ours{} keeps the moving objects near their true masks, while $A^0$ misjudges their size or lets them drift, and the video-only agent misplaces them.} Two PhysInOne videos at three times, one method per row. In sample 1, both objects have rolled under the board's edge by 2\,s. \Cref{fig:full-overlay,fig:results-qualitative-other} show further scenes.}
\label{fig:results-qualitative}
\end{figure*}

\begin{table*}[t]
\centering
\small
\begin{tabular}{@{}l@{\hspace{4pt}}c@{\hspace{4pt}}c@{\hspace{4pt}}c@{\hspace{4pt}}c@{\hspace{4pt}}c@{\hspace{4pt}}c@{\hspace{4pt}}c@{\hspace{4pt}}c@{\hspace{4pt}}c@{}}
\toprule
 & \multicolumn{5}{c}{Single objects, 3D} & \multicolumn{1}{c}{Pairs} & \multicolumn{1}{c}{2D} & \multicolumn{2}{c}{Cost} \\
\cmidrule(lr){2-6} \cmidrule(lr){7-7} \cmidrule(lr){8-8} \cmidrule(lr){9-10}
Method & Pos. $\downarrow$ & Depth $\downarrow$ & Vel. $\downarrow$ & Scale $\downarrow$ & Chamfer $\downarrow$ & Coll.\ F1 $\uparrow$ & Mask IoU $\uparrow$ & Min.\ $\downarrow$ & Tok./sub.\ (M) $\downarrow$ \\
\midrule
w/o $\mathcal{A}$, structure & 2.04 & 0.88 & 3.84 & 0.327 & 1.38 & 0.17 & 0.44 & 23.4 & \textbf{0.48} \\
w/o $\mathcal{A}$ & 3.11 & 1.59 & 5.49 & 0.650 & 3.00 & 0.00 & 0.26 & 30.0 & 1.12 \\
w/o $\mathcal{E}$, $f$ & 1.34 & \underline{0.62} & 3.57 & 0.209 & 1.04 & \textbf{0.40} & 0.43 & 30.0 & 0.66 \\
w/o $f$ & \underline{1.15} & \textbf{0.45} & \underline{3.27} & 0.218 & 0.86 & \underline{0.31} & \underline{0.54} & 19.4 & 0.79 \\
w/o $\mathcal{E}$ & \textbf{1.10} & 0.71 & \textbf{3.14} & \underline{0.204} & \underline{0.78} & 0.25 & 0.51 & \underline{19.1} & 1.00 \\
\ours{} & \textbf{1.10} & 0.63 & 3.28 & \textbf{0.163} & \textbf{0.72} & 0.22 & \textbf{0.56} & \textbf{8.9} & \underline{0.54} \\
\bottomrule
\end{tabular}

\caption{\textbf{Without the library, accuracy is lowest on every metric; without the memory or feedback, the search is slower.} Medians over the 34 PhysInOne evaluation videos (31 with true collisions); best in bold, runner-up underlined. Min.: median time, in minutes, until the best score so far reaches a per-video target score (\cref{app:metrics}). Tok./sub.: median tokens per submission, in millions.}
\label{tab:ablations}
\end{table*}

\subsection{Setup}
\label{sec:exp-setup}

\paragraph{Datasets.} We evaluate on 100 synthetic videos split evenly between three datasets: CLEVRER (33 videos)~\cite{yi2019clevrer}, Physion++ (33 videos)~\cite{tung_physion_nodate} and PhysInOne (34 videos)~\cite{zhou_physinone_2026}. CLEVRER tests chains of collisions between simple objects on a flat floor, some entering partway through the clip. Physion++ varies mass, friction and restitution across six rigid-body scenarios, so that these properties are revealed only by the motion. PhysInOne covers everyday objects with realistic shapes and textures in diverse backgrounds, from which we use videos of purely rigid motion (\cref{app:datasets}).

\paragraph{Protocol.} The low-level features $\mathbf{Z}$ are estimated from the video alone (\cref{app:features}). A Qwen3.8 Flash-Next~\cite{qiu2026qwen38next} agent lists the assets the simulation needs, which SAM~3~\cite{carion2026sam} segments and tracks; SAM~3D~\cite{chen2026sam} generates candidate meshes for each object, of which the agent picks one; and VGGT-Omega~\cite{wang2026vggtomega} estimates non-metric depth and cameras. The video-only agent receives only the frames and the same meshes. Each method has one session per video, limited to 30 minutes, uses Qwen3.8 Flash-Next, and returns the submission with the highest score $e$.

\paragraph{Metrics.} We score the returned reconstruction over the moving objects that $\mathbf{Z}$ contains, matched to the ground truth by mask overlap. As a monocular video fixes the scene only up to scale, we first align it through the cameras with one fitted scale factor (\cref{app:results}). Lengths are then measured in units of each object's size, as pose estimation measures errors in object diameters~\cite{xiang2018posecnn}, so that scenes of different sizes count alike. For single objects, we report the RMSE over the rollout of position, of its component along the camera's axis (depth) and of velocity, and the relative error of each object's scale. To include shape and orientation, we report the Chamfer distance~\cite{fan2017point} between each object's true and reconstructed surfaces, which counts errors of pose and of the generated shape alike. For pairs of objects, collision F1 matches simulated collisions to true ones by the pair of objects involved. For appearance, we report the IoU of rendered and true masks (see \cref{app:metrics}).

\subsection{Comparison with baselines}
\label{sec:exp-baselines}

The initial algorithm $A^0$, run once, represents a hand-designed pipeline; as it is also where a session of \ours{} starts, comparing the two measures what the session adds. The video-only agent searches over scenes instead: given the frames and the generated meshes, but no score or feedback, it writes the scene itself and compares its renders with the video to choose which proposal to return.

\paragraph{Searching over scenes.} The video-only agent trails both methods that start from $\mathbf{Z}$ (\cref{tab:baselines}). Its position RMSE of 2.60 object sizes compares with 1.72 for $A^0$ and 0.99 for \ours{}, and its mask IoU of 0.22 is about a third of \ours{}'s 0.62, as its objects often sit away from where the video shows them (\cref{fig:results-qualitative}).

\paragraph{Improvement over $A^0$.} Over a session, \ours{} improves on $A^0$ on most videos (\cref{fig:anytime}): position on 74 of 100, depth on 68, velocity on 74, Chamfer distance on 76 and mask IoU on 97. The gains are largest in 3D on CLEVRER, where the median position error falls to 0.63 of $A^0$'s and the Chamfer distance to 0.61. On PhysInOne and Physion++, the median position error falls to 0.84 and 0.70 of $A^0$'s, and the Chamfer distance to 0.72 and 0.75. Because $e$ compares masks in 2D, the returned submission can be worse in 3D: position RMSE is worse than $A^0$'s on 22 of 100 videos, but mask IoU on only 3.

\paragraph{The score as a proxy.} \ours{} never sees the true scene, so its only evidence of improvement during a session is $e$, computed from $\mathbf{Z}$. On every dataset, videos with a larger gain in $e$ also gain more in 3D (\cref{fig:proxy}): Spearman's $\rho$ with the ratio of position RMSE to $A^0$'s is $-0.61$ on PhysInOne, $-0.56$ on CLEVRER and $-0.59$ on Physion++, and $-0.59$ to $-0.62$ for Chamfer distance. A higher $e$ marks a better 3D scene, though the relation is moderate.

\subsection{Ablations}
\label{sec:exp-ablations}

\Cref{tab:ablations} removes one part of the harness at a time. Without the library, the structure and the memory (w/o $\mathcal{A}$, structure), the agent writes the reconstruction $(\mathcal{S}, \mathcal{C})$ itself, though its scripts may still call the simulator, renderer and score. w/o $\mathcal{A}$ has no $A^0$ and writes every method itself. w/o $\mathcal{E}$ keeps no record of earlier runs and reuses no results, so each run recomputes every node and reports only in its output. w/o $f$ returns only the score $e$, without the per-object feedback or the nodes' diagnostics, and w/o $\mathcal{E}, f$ removes both.

\paragraph{Library and structure.} Of all the ablations, removing the library reduces accuracy the most. Writing every method in a 30-minute session, w/o $\mathcal{A}$ ends with the largest errors of any row, a position RMSE of 3.11 object sizes, a collision F1 of 0 and a mask IoU of 0.26. Writing the scene directly performs better: w/o $\mathcal{A}$, structure fits the scene's values to the score by trial and error, and works well on videos with few, simple objects. Its errors, however, remain well above \ours{}'s, with a position RMSE of 2.04 to \ours{}'s 1.10, and it takes a median of 23.4 minutes to reach the common target, where \ours{} takes 8.9, while spending more than twice as many tokens per session, 12.5M where \ours{} spends 5.3M.

\paragraph{Memory and feedback.} Removing the memory, the feedback or both leaves position RMSE between 1.10 and 1.34, level with or close to \ours{}'s 1.10, and improves collision F1, as two of these agents also do velocity. These agents, however, raise the Chamfer distance from 0.72 to between 0.78 and 1.04, lower mask IoU from 0.56 to between 0.43 and 0.54, and slow the search: they need 19 to 30 minutes to reach the common target, where \ours{} needs 8.9. The memory and feedback thus make the search faster and each attempt cheaper: an edit reruns only what it changes, and the feedback shows which object and frames to fix, so \ours{} spends a median of 0.54M tokens per submission, where these agents spend 0.66M to 1.00M.

\section{Limitations}
\label{sec:limitations}

Our work is a first step towards general-purpose agentic algorithm discovery, and it has several limitations in its current form. We evaluate on synthetic rigid-body scenes only; real-world videos, articulated or deformable bodies and more complex environments remain open. The score measures visual agreement, which does not guarantee physically correct or uniquely identifiable scene properties. \ours{} also inherits the errors of the pre-trained models that estimate $\mathbf{Z}$: an object the front end misses cannot be reconstructed, and estimated depth and generated meshes bound the precision of the fitted scene. Finally, performance depends on the underlying coding agent, the initial algorithm, the library of methods and the computational budget, and more work is needed to assess robustness across agents.

\section{Conclusion}
\label{sec:conclusion}
In this work, we introduced \ours{}, which casts monocular video-to-simulation as a search over reconstruction algorithms rather than over scenes. By pairing a coding agent, which designs the algorithm for each video, with numerical methods that fit every scene value to low-level visual features, \ours{} combines the adaptability of agents with the precision of numerical estimation. We verify the efficacy of this approach on a testbed of 100 synthetic rigid-body videos, where \ours{} outperforms a hand-designed pipeline and a video-only agent on every metric, cutting position error by 42\% and $2.6\times$ respectively.

\ours{} is agnostic to the agent and the vision models it uses for low-level features, so improvements in multimodal agents will yield better algorithm design, and improvements in segmentation, geometry and mesh generation will yield more precise features for those algorithms to fit. More accurate video-to-simulation would, in turn, make the abundance of everyday video a scalable source of simulation-ready scenes, for evaluating and training robot policies, supervising the physical reasoning of vision-language models, and training feed-forward models of physical scenes. Our results suggest that letting agents design algorithms, rather than set values, is a promising direction toward simulations that are both adaptive and precise.

{
    \small
    \bibliographystyle{ieeenat_fullname}
    \bibliography{bibliography,supp_bibliography}
}

\clearpage
\onecolumn

\appendix

\section{The scene, camera, simulator, renderer and evaluation}
\label{app:scene}

This section describes the scene $\mathcal{S}$, camera $\mathcal{C}$, simulator $F$ and renderer $R$ of \cref{sec:setup} in full (\cref{app:scene-scene,app:scene-camera,app:scene-sim,app:scene-render}), and the evaluation $E$ and its feedback (\cref{app:scene-eval}). Throughout, a time-indexed quantity written without its subscript denotes the full trajectory, for example $\mathbf{x} = \{\mathbf{x}_t\}_{t \in \mathcal{T}}$ over a time grid $\mathcal{T}$.

\subsection{Scene}
\label{app:scene-scene}

A scene is defined as a tuple $\mathcal{S} = \big(\mathcal{B},\, \mathcal{G},\, \mathbf{x}_0,\, \boldsymbol{\beta}\big)$ of rigid bodies $\mathcal{B}$, static surfaces $\mathcal{G}$, the bodies' initial states $\mathbf{x}_0$ and global parameters $\boldsymbol{\beta}$. \Cref{tab:scene} lists every component.

\paragraph{Rigid bodies.} Each rigid body $\mathcal{B}^i \in \mathcal{B}, i=1, ..., N_{\mathcal{B}}$, is a tuple $\mathcal{B}^i = \big(\mathcal{M}^i,\, \mathcal{M}^i_{\text{col}},\, s^i,\, \boldsymbol{\alpha}^i\big)$
consisting of:
\begin{itemize}
    \item \textit{\uline{Triangle mesh}}: $\mathcal{M}^i = (\mathbf{V}^i, \mathbf{F}^i)$, with vertices $\mathbf{V}^i \in \mathbb{R}^{n_v^i \times 3}$ and faces $\mathbf{F}^i \in \{1, \dots, n_v^i\}^{n_f^i \times 3}$, used for rendering;
    \item \textit{\uline{Collision geometry}}: $\mathcal{M}^i_{\text{col}}$, with which the simulator collides the body: either a primitive (a sphere, a box or a cylinder) or a set of convex pieces;
    \item \textit{\uline{Isotropic scale factor}}: $s^i \in \mathbb{R}_{>0}$, which multiplies both;
    \item \textit{\uline{Material parameters}}: $\boldsymbol{\alpha}^i \in \mathcal{A}_{\text{mat}} \subseteq \mathbb{R}^{d_\alpha}$, such as mass and friction (\cref{tab:materials}).
\end{itemize}

\paragraph{Body states.} The state of body $i$ at time $t$ is
\begin{equation*}
    \mathbf{x}^i_t = \big(\mathbf{p}^i_t,\, \mathbf{q}^i_t,\, \mathbf{v}^i_t,\, \boldsymbol{\omega}^i_t\big) \in \mathcal{X} = \mathbb{R}^3 \times \mathbb{S}^3 \times \mathbb{R}^3 \times \mathbb{R}^3,
\end{equation*}
where $\mathbf{p}^i_t$ is the body's position and $\mathbf{q}^i_t$ its orientation as a unit quaternion, which together form its pose, and $\mathbf{v}^i_t$ and $\boldsymbol{\omega}^i_t$ are its linear and angular velocities. The scene specifies the initial joint state needed to evolve the simulation under $F$, 
\begin{equation*}
    \mathbf{x}_0 = \big(\mathbf{x}^1_0, \dots, \mathbf{x}^{N_{\mathcal{B}}}_0\big) \in \mathcal{X}^{N_{\mathcal{B}}}.
\end{equation*}

\paragraph{Static surfaces.} Static surfaces, such as floors, walls and platforms, never move. Each static surface $j \in \mathcal{G}$ is a tuple $\mathcal{G}^j = \big(\mathcal{H}^j,\, \boldsymbol{\alpha}^j\big)$ consisting of:
\begin{itemize}
    \item \textit{\uline{Geometry}}: $\mathcal{H}^j$, given in the world frame at its real size, with which the simulator collides the bodies and which occludes what lies behind it when rendered, such as a plane or a mesh held still;
    \item \textit{\uline{Material parameters}}: $\boldsymbol{\alpha}^j \in \mathbb{R}^{d_s}$, the per-shape parameters of \cref{tab:materials}, such as friction and the contact's stiffness and damping.
\end{itemize}

\paragraph{Global parameters.} The vector $\boldsymbol{\beta} \in \mathbb{R}^{d_\beta}$ consists of simulator parameters which are not tied to a single body. These include global physical parameters, such as the direction of gravity, and the simulation's own parameters, such as its step $\delta t$. The step sets the uniform grid $\mathcal{T}_{\text{sim}}$ over the clip $[0, T]$ on which the simulation runs,
\begin{equation*}
    \mathcal{T}_{\text{sim}} = \{k\,\delta t \;:\; k \in \mathbb{N},\ k\,\delta t \le T\},
\end{equation*}
while frames are observed only at the times $\mathcal{T}_{\text{obs}} \subset [0, T]$ of the input video, which are typically much sparser. An observation time $t \in \mathcal{T}_{\text{obs}}$ need not fall on the simulation grid. The state $\mathbf{x}_t$ is then interpolated between the two neighbouring steps, linearly for positions and velocities and by normalised linear interpolation for orientations.

\begin{table}[t]
\centering
\small
{\renewcommand{\arraystretch}{1.25}%
\begin{tabularx}{\linewidth}{|l|l|X|}
\hline
\textbf{Symbol} & \textbf{Domain} & \textbf{Meaning} \\
\hline
\multicolumn{3}{|l|}{\textit{Each rigid body $i \in \mathcal{B}$}} \\
\hline
$\mathcal{M}^i = (\mathbf{V}^i, \mathbf{F}^i)$ & mesh & Shape that is rendered \\
\hline
$\mathcal{M}^i_{\text{col}}$ & primitive or convex pieces & Shape that collides \\
\hline
$s^i$ & $\mathbb{R}_{>0}$ & Scale \\
\hline
$\boldsymbol{\alpha}^i$ & $\mathbb{R}^{d_\alpha}$ & Material parameters \\
\hline
$\mathbf{x}^i_0 = (\mathbf{p}^i_0, \mathbf{q}^i_0, \mathbf{v}^i_0, \boldsymbol{\omega}^i_0)$ & $\mathcal{X}$ & Initial pose and velocity \\
\hline
\multicolumn{3}{|l|}{\textit{Each static surface $j \in \mathcal{G}$}} \\
\hline
$\mathcal{H}^j$ & plane or mesh & Geometry, held still \\
\hline
$\boldsymbol{\alpha}^j$ & $\mathbb{R}^{d_s}$ & Per-shape material parameters \\
\hline
\multicolumn{3}{|l|}{\textit{The scene and the camera}} \\
\hline
$\boldsymbol{\beta}$ & $\mathbb{R}^{d_\beta}$ & Global parameters, such as gravity's direction $\hat{\mathbf{g}}$ and the step $\delta t$ \\
\hline
$\mathbf{K}$ & $\mathbb{R}^{3 \times 3}$ & Intrinsics \\
\hline
$[\mathbf{R}^c_t \mid \mathbf{p}^c_t]$ & $SE(3)$ & Extrinsics at observation $t$ \\
\hline
\end{tabularx}}
\caption{\textbf{The components of a reconstruction $(\mathcal{S}, \mathcal{C})$.}}
\label{tab:scene}
\end{table}

\subsection{Camera}
\label{app:scene-camera}

The camera $\mathcal{C} = \Big(\mathbf{K},\, \big\{[\mathbf{R}^c_t \mid \mathbf{p}^c_t]\big\}_{t \in \mathcal{T}_{\text{obs}}}\Big)$ is a pinhole camera model, consisting of a single set of intrinsics $\mathbf{K} \in \mathbb{R}^{3 \times 3}$ and extrinsics $[\mathbf{R}^c_t \mid \mathbf{p}^c_t] \in SE(3)$ for each observation $t \in \mathcal{T}_{\text{obs}}$.

\subsection{Simulator}
\label{app:scene-sim}

The simulator is a discrete-time flow operator $F$, obtained by numerically integrating the equations of motion for rigid-body dynamics with step $\delta t$. It advances the joint state $\mathbf{x}_t$ of all bodies from the initial condition $\mathbf{x}_0$,
\begin{equation*}
    \mathbf{x}_t = F\big(\mathbf{x}_0;\, \mathcal{B}, \mathcal{G}, \boldsymbol{\beta}, t\big), \qquad t \in \mathcal{T}_{\text{sim}}.
\end{equation*}

We implement $F$ using MuJoCo\suppcite{todorov2012mujoco}, with each rigid body $\mathcal{B}^i \in \mathcal{B}$ a free body and each static surface $\mathcal{G}^j \in \mathcal{G}$ fixed in the world. We set the friction cone to elliptic, and turn on multi-CCD, which finds several contact points between two flat faces in contact. The agent may change the step $\delta t$, the direction of gravity, and every material parameter in \cref{tab:materials}. Every other setting is left at MuJoCo's default.

\begin{table}[t]
\centering
\small
{\renewcommand{\arraystretch}{1.25}%
\begin{tabularx}{\linewidth}{|l|l|l|X|}
\hline
\textbf{Parameter} & \textbf{Of} & \textbf{Default} & \textbf{Meaning} \\
\hline
Mass & body & 1\,kg & Only ratios between bodies are observable \\
\hline
Mass spread & body & $(1, 1, 1)$ & Second moments of the mass along the principal axes, relative to a uniform density \\
\hline
Centre-of-mass offset & body & $\mathbf{0}$\,m & From the shape's centre, in body axes \\
\hline
Linear damping & body & 0\,s$^{-1}$ & Decay rate of the linear velocity \\
\hline
Angular damping & body & 0.05\,s$^{-1}$ & Decay rate of the angular velocity \\
\hline
Friction & shape & $(0.054, 0.005, 0.0001)$ & Sliding, torsional and rolling; only sliding acts at contact dimension 3 \\
\hline
Contact time constant, damping ratio & shape & $(0.05\,\text{s}, 1)$ & The contact's spring and damper; a damping ratio below 1 bounces \\
\hline
Contact impedance & shape & $(0.9, 0.95, 0.001, 0.5, 2)$ & How the contact's stiffness grows with penetration \\
\hline
Margin, gap & shape & 0\,m, 0\,m & Distance at which a contact is detected, and the part of it where the contact is inactive \\
\hline
Mixing weight, priority & shape & 1, 0 & How the two shapes of a contact combine their parameters \\
\hline
\end{tabularx}}
\caption{\textbf{The simulator's material parameters $\boldsymbol{\alpha}$.}}
\label{tab:materials}
\end{table}

\subsection{Renderer}
\label{app:scene-render}

The renderer $R$ produces a frame $\hat{\mathbf{v}}_t$ from the simulated state $\mathbf{x}_t$ at each observed time $t \in \mathcal{T}_{\text{obs}}$,
\begin{equation*}
    \hat{\mathbf{v}}_t(\mathcal{S}, \mathcal{C}) = R\big(\mathcal{B}, \mathcal{G}, \mathbf{x}_t;\, \mathbf{K}, [\mathbf{R}^c_t \mid \mathbf{p}^c_t]\big), \qquad \mathbf{x}_t = F\big(\mathbf{x}_0;\, \mathcal{B}, \mathcal{G}, \boldsymbol{\beta}, t\big), \qquad t \in \mathcal{T}_{\text{obs}}.
\end{equation*}

Our renderer's output for frame $t$ is a mask $\hat{\mathbf{m}}^j_t$ for each object $j$ drawn as a mesh, moving or static, a depth map $\hat{\mathbf{D}}_t$ and a colour image $\hat{\mathbf{I}}_t$,
\begin{equation*}
    \hat{\mathbf{v}}_t = \Big( \big\{\hat{\mathbf{m}}^j_t\big\}_{j},\, \hat{\mathbf{D}}_t,\, \hat{\mathbf{I}}_t \Big), \qquad \hat{\mathbf{m}}^j_t \in [0, 1]^{H \times W}, \quad \hat{\mathbf{D}}_t \in \mathbb{R}_{\geq 0}^{H \times W}, \quad \hat{\mathbf{I}}_t \in [0, 1]^{H \times W \times 3}.
\end{equation*}
The masks and depth take the same form as the masks $\mathbf{m}^j_t$ and depth $\mathbf{D}_t$ in $\mathbf{Z}$ (\cref{eq:low-level}), so that the evaluation $E$ can compare them pixel by pixel (\cref{sec:feedback}). The colour image $\hat{\mathbf{I}}_t$ flat-shades every body and surface $j$ in its median colour in the input frames $\mathbf{v}_t$ over its masks $\mathbf{m}^j_t$, and is for the agent to compare with $\mathbf{v}_t$. We rasterise all objects together through the pinhole camera with nvdiffrast\suppcite{laine2020modular}, with depth testing, so that each mask holds only the visible part of its mesh. Antialiasing makes the masks differentiable with respect to the poses, scales and camera, which the joint visual refinement uses (\cref{app:pipeline}).

\subsection{Evaluation and feedback}
\label{app:scene-eval}

The evaluation $E$ of \cref{sec:feedback} simulates a reconstruction once with $F$, from its initial states at $t = 0$ to the end of the clip, and renders it with $R$ at every observed time through the camera for that frame. All objects are rendered together, so an object occluded by another in the video is occluded in the rendering too.

\paragraph{Feedback table.} The feedback $f$ is a table with one row per object and observed frame. \Cref{tab:feedback-columns} lists the columns. Positions and pixel counts are in the input video's pixels, and lengths in the reconstruction's units. \Cref{fig:feedback-excerpt} shows an excerpt from one session.

\begin{table}[h]
\centering
\small
{\renewcommand{\arraystretch}{1.25}%
\begin{tabularx}{\textwidth}{|l|X|}
\hline
\textbf{Columns} & \textbf{Meaning} \\
\hline
\texttt{observation}, \texttt{body} & The observed frame and the object. \\
\hline
\texttt{obs\_px}, \texttt{drawn\_px} & The number of pixels in the observed mask and in the rendered one. \\
\hline
\texttt{iou} & The mask IoU of the rendered and the observed mask, undefined where neither has a pixel. \\
\hline
\texttt{obs\_cx}, \texttt{obs\_cy}, \texttt{drawn\_cx}, \texttt{drawn\_cy} & The centroids of the observed and the rendered mask. \\
\hline
\texttt{obs\_x0}, \dots, \texttt{obs\_y1}, \texttt{drawn\_x0}, \dots, \texttt{drawn\_y1} & The bounding boxes of the observed and the rendered mask, as their first and last column and row. \\
\hline
\texttt{depth\_diff}, \texttt{depth\_abs\_err} & Over the pixels in both masks where the observed depth is known, the mean of the rendered minus the observed depth, positive where the object is rendered behind where it is seen, and the mean of its absolute value. \\
\hline
\texttt{lowest\_point} & The height of the object's lowest collision point above the ground, negative below it. \\
\hline
\texttt{overlap}, \texttt{overlap\_with}, \texttt{overlap\_share} & The depth of the object's deepest interpenetration with another object, that object, and the depth as a share of the smaller dimension of the thinner of the two. \\
\hline
\texttt{overlap\_held\_s} & How long that interpenetration lasts, in seconds. Contacts in the simulator are soft, so objects overlap briefly during impacts, but an overlap held much longer means that they have sunk into each other. \\
\hline
\end{tabularx}}
\caption{\textbf{Columns of the feedback table}, one row per object and observed frame.}
\label{tab:feedback-columns}
\end{table}

\paragraph{Score.} The score $e$ is the IoU averaged over the frames in which each object is observed or rendered, with the moving and the static objects weighted equally.

\begin{figure}[h]
\centering
\begin{minipage}{\linewidth}
\begin{Verbatim}[commandchars=\\\{\},fontsize=\scriptsize]
 observation                  body  obs_px  drawn_px     iou  ...  obs_cy  drawn_cy  depth_diff  lowest_point  ...
         ...                   ...     ...       ...     ...  ...     ...       ...         ...           ...  ...
          10        o6_orange_ball     \hlA{872}       \hlA{446}   0.113  ...   \hlA{337.5}     \hlA{321.2}       \hlA{0.384}         0.050  ...
          10  o7_white_pegged_cube    \hlA{3715}      \hlA{2835}   0.302  ...   \hlA{369.5}     \hlA{351.1}       \hlA{0.231}         0.178  ...
          10   o3_smooth_pale_slab   94506     90751   \hlC{0.859}  ...   388.3     380.9       0.134         0.009  ...
          10       o4_wooden_chair   10907      9920   \hlC{0.858}  ...    31.5      29.8       0.246         0.000  ...
         ...                   ...     ...       ...     ...  ...     ...       ...         ...           ...  ...
          40        o6_orange_ball       \hlB{0}         \hlB{0}     NaN  ...     NaN       NaN         NaN        -0.008  ...
          40  o7_white_pegged_cube       \hlB{0}       \hlB{350}   0.000  ...     NaN     371.9         NaN        \hlB{-0.034}  ...
         ...                   ...     ...       ...     ...  ...     ...       ...         ...           ...  ...
\end{Verbatim}
\end{minipage}
\caption{\textbf{An excerpt of a feedback table} from PhysInOne 10, at two frames, with some rows and columns left out. At frame 10, the ball and the bottle are rendered smaller than observed, higher in the image and behind where they are seen (highlighted in \protect\hlA{blue}). At frame 40, the bottle is rendered where nothing is observed and has sunk 3.4\,cm below the ground, while the ball is neither observed nor rendered (highlighted in \protect\hlB{orange}). The static slab and chair match closely (highlighted in \protect\hlC{green}).}
\label{fig:feedback-excerpt}
\end{figure}

\section{The initial library of methods}
\label{app:pipeline}

This section details the loss functions that the methods share, the initial implementation of each method in the library $\mathcal{A}$ (\cref{sec:library}), and how the initial algorithm $A^0$ composes them. Each method is a starting point, which the agent may edit or replace.

\subsection{Loss functions}
\label{app:losses}

\paragraph{Pixel loss.} Several methods fit scene or camera parameters $\boldsymbol{\theta}$ by rendering them and comparing the result with $\mathbf{Z}$ through the pixel loss, the average over a set $\Omega$ of pairs of a frame $t$ and an object $i$ of the mask and depth terms of Diff-DOPE \cite{tremblay2023diffdope}. It takes one of two forms, depending on whether each object is rendered individually, as in registration, or jointly with the other objects, as in the joint refinement:
\begin{itemize}
    \item \textit{\uline{Rendered individually}}: the other objects are not drawn, yet they can hide object $i$, so the mask term leaves out the pixels $\mathcal{O}^i_t$ where it is occluded,
    \begin{equation*}
        \mathcal{L}_{\text{pix}}(\boldsymbol{\theta};\, \Omega) = \frac{1}{|\Omega|} \sum_{(t, i) \in \Omega} \Big( \lambda^i_{\text{m},t} \sum_{\mathbf{u} \notin \mathcal{O}^i_t} \big|\hat{\mathbf{m}}^i_t(\mathbf{u}; \boldsymbol{\theta}) - \mathbf{m}^i_t(\mathbf{u})\big| + \lambda^i_{\text{d},t} \sum_{\mathbf{u}} \mathbf{m}^i_t(\mathbf{u}) \big|\hat{\mathbf{D}}_t(\mathbf{u}; \boldsymbol{\theta}) - \mathbf{D}_t(\mathbf{u})\big| \Big),
    \end{equation*}
    where $\hat{\mathbf{m}}^i_t$ and $\hat{\mathbf{D}}_t$ are the mask and depth rendered from $\boldsymbol{\theta}$, $\mathbf{m}^i_t$ and $\mathbf{D}_t$ those in $\mathbf{Z}$, with the depth term counting only pixels where $\mathbf{D}_t$ is defined, and the weights $\lambda^i_{\text{m},t}$ and $\lambda^i_{\text{d},t}$ set how much the mask and depth of object $i$ at frame $t$ count. A pixel $\mathbf{u}$ is in $\mathcal{O}^i_t$ when it lies in the observed mask $\mathbf{m}^j_t$ of another object $j$, and the observed depth there is nearer than the rendered depth $\hat{\mathbf{D}}_t(\mathbf{u})$ by more than $\epsilon$. Pixels within 2\,px of a mask edge have no observed depth (\cref{app:features}); for this test only, each takes the depth of the nearest pixel of the same mask that has one;
    \item \textit{\uline{Rendered jointly}}: objects occlude one another through the renderer's depth test (\cref{app:scene-render}), so each rendered mask already holds only the visible part of its object, and every pixel counts,
    \begin{equation*}
        \mathcal{L}_{\text{pix}}(\boldsymbol{\theta};\, \Omega) = \frac{1}{|\Omega|} \sum_{(t, i) \in \Omega} \Big( \lambda^i_{\text{m},t} \sum_{\mathbf{u}} \big|\hat{\mathbf{m}}^i_t(\mathbf{u}; \boldsymbol{\theta}) - \mathbf{m}^i_t(\mathbf{u})\big| + \lambda^i_{\text{d},t} \sum_{\mathbf{u}} \mathbf{m}^i_t(\mathbf{u}) \big|\hat{\mathbf{D}}_t(\mathbf{u}; \boldsymbol{\theta}) - \mathbf{D}_t(\mathbf{u})\big| \Big).
    \end{equation*}
\end{itemize}
We use $\lambda^i_{\text{m},t} = \lambda_{\text{m}} / a^i_t$ and $\lambda^i_{\text{d},t} = \lambda_{\text{d}} / a^i_t$, with $a^i_t$ the area of $\mathbf{m}^i_t$, so that each object and frame is normalised by its own mask area; in a frame where object $i$ is not observed, $a^i_t$ is the mean of its areas over $\Omega$. For a single frame we write $\mathcal{L}_{\text{pix}}(\boldsymbol{\theta};\, t)$, and for a set of frames $\mathcal{L}_{\text{pix}}(\boldsymbol{\theta};\, \mathcal{T})$, over every object fitted.

\paragraph{Pose loss.} $\mathcal{L}_{\text{pose}}(\boldsymbol{\theta};\, \Omega)$ measures how far the poses $(\mathbf{p}^i_t, \mathbf{q}^i_t)$ given by $\boldsymbol{\theta}$ lie from target poses $(\bar{\mathbf{p}}^i_t, \bar{\mathbf{q}}^i_t)$ over the set $\Omega$ of frames and objects that have a target,
\begin{equation*}
    \mathcal{L}_{\text{pose}}(\boldsymbol{\theta};\, \Omega) = \frac{1}{|\Omega|} \sum_{(t, i) \in \Omega} \Big( \lambda^i_{\text{p},t}\, \|\mathbf{p}^i_t - \bar{\mathbf{p}}^i_t\|^2 + \lambda^i_{\text{q},t}\, \angle(\mathbf{q}^i_t, \bar{\mathbf{q}}^i_t)^2 \Big),
\end{equation*}
where $\angle(\mathbf{q}, \mathbf{q}')$ is the angle between two orientations, and the weights $\lambda^i_{\text{p},t}$ and $\lambda^i_{\text{q},t}$ set how much the position and orientation of object $i$ at frame $t$ count. Each method that uses it sets the targets and weights.

\subsection{Methods}
\label{app:methods}

\paragraph{Static surfaces.} For each static surface $j \in \mathcal{G}$ without a mesh, the method unprojects its masked depth into the points $\mathcal{U}^j = \{\mathbf{U}_t(\mathbf{u}) : \mathbf{m}^j_t(\mathbf{u}) = 1\}$. The ground, which the front end labels (\cref{app:features}), is fitted as a plane with unit normal $\mathbf{n}$ by RANSAC \cite{fischler1981random} on its points, with $\mathbf{n}$ facing the camera. Any other such surface becomes a thin convex prism: its plane is found by Open3D's planar-patch detection\suppcite{zhou2018open3d,araujo2020robust}, and the convex hull of its points projected onto that plane is extruded by $\tau$ behind its visible face. A static object with a mesh is instead fitted like a body by the scale and pose methods, and held at one pose. For each surface, the method reports the share of its points that lie on the fitted plane, their RMS distance to it, their extent relative to all of the object's points and its size, and, for a surface other than the ground, its tilt from the ground. It also reports each body's height above the ground at the first frame where it is observed, which shows whether the ground lies where the objects rest on it.

\paragraph{Object scale.} Two methods set the isotropic scale $\tilde{s}^i$ of an object $i$:
\begin{itemize}
    \item \textit{\uline{Registration}}: the method takes as the anchor frame $t^i_{\text{a}}$ the frame where $\mathbf{m}^i_t$ is largest, expresses the mesh in its own principal axes, and takes $\mathbf{R}^i_0$, the principal axes of the object's observed points at that frame. With only object $i$ rendered, it then solves
    \begin{equation*}
        (\tilde{s}^i, \tilde{\mathbf{p}}^i_{t^i_{\text{a}}}, \tilde{\mathbf{q}}^i_{t^i_{\text{a}}}) = \operatorname*{arg\,min}_{s, \mathbf{p}, \mathbf{q}}\; \mathcal{L}_{\text{pix}}\big(s, \mathbf{p}, \mathbf{q};\, t^i_{\text{a}}\big)
    \end{equation*}
    by CMA-ES\suppcite{hansen2001completely} over $(\log s, \mathbf{p}, \mathbf{q})$, from the best few of the 24 starts $\mathbf{R}^i_0 \mathbf{P}_k$, which align the two sets of principal axes in every order and direction, where $\mathbf{P}_k$ are the rotations that permute and flip the coordinate axes. A fit is accepted when its visible IoU is at least 0.85 and its depth error is at most 3\% of the median depth; otherwise the search runs again with more restarts, from other frames for a static object, and the best fit is kept;
    \item \textit{\uline{Contact rescaling}}: for an object declared to touch fitted geometry $\mathcal{H}$ at frames $\mathcal{T}_{\text{c}}$, the method corrects the scale found by registration once the object has been tracked. Moving an object along the camera's rays while scaling it by the same factor leaves its silhouettes unchanged, so the method chooses a single factor $\kappa > 0$ that scales the object and moves its whole track along the rays,
    \begin{equation*}
        \tilde{s}^i \leftarrow \kappa\, \tilde{s}^i, \qquad \tilde{\mathbf{p}}^i_t \leftarrow \mathbf{c}_t + \kappa\, \big(\tilde{\mathbf{p}}^i_t - \mathbf{c}_t\big) \quad \text{for every } t,
    \end{equation*}
    where $\mathbf{c}_t = -(\tilde{\mathbf{R}}^c_t)^\top \tilde{\mathbf{p}}^c_t$ is the camera's centre at frame $t$ in $\mathbf{Z}$, such that the object touches $\mathcal{H}$ at the frames $\mathcal{T}_{\text{c}}$ without penetrating it. It scales the object's observed depth by $\kappa$ too, so that later methods compare depth consistently.
\end{itemize}
Registration reports the scale it found and its ratio to the starting scale, the visible IoU and depth error at the anchor frame, whether the fit passed the acceptance test, and each restart's starting orientation, loss and scale. Restarts that end at different scales with similar losses show that the view is ambiguous. Contact rescaling reports the factor $\kappa$ and, at each contact frame, how many of the mesh's points fall inside the mask. Both save three images of the object, at its anchor frame or at its first contact frame: the input frame, the frame with the fitted mesh drawn in, and a map that colours each pixel by whether the object is both rendered and observed there, rendered only, or observed only.

\begin{figure}[!htbp]
\centering
\includegraphics[width=0.32\textwidth]{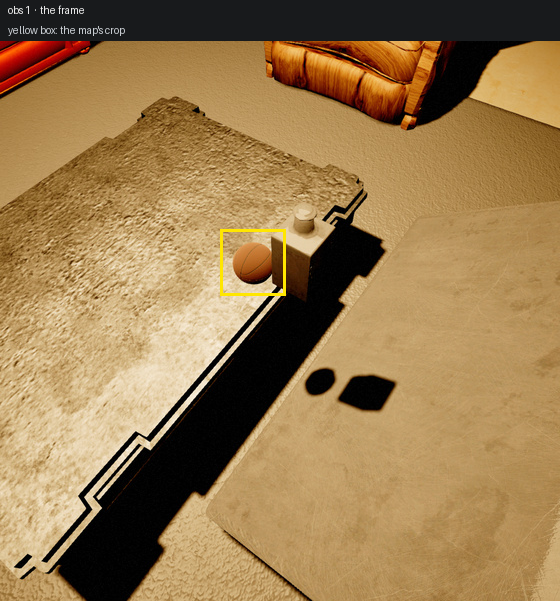}\hfill
\includegraphics[width=0.32\textwidth]{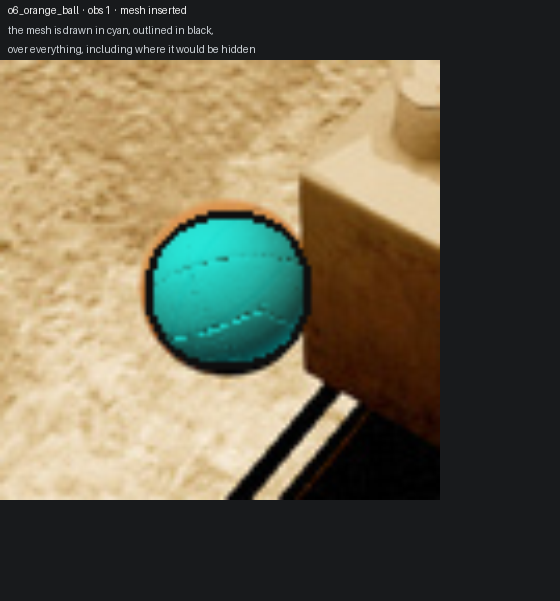}\hfill
\includegraphics[width=0.32\textwidth]{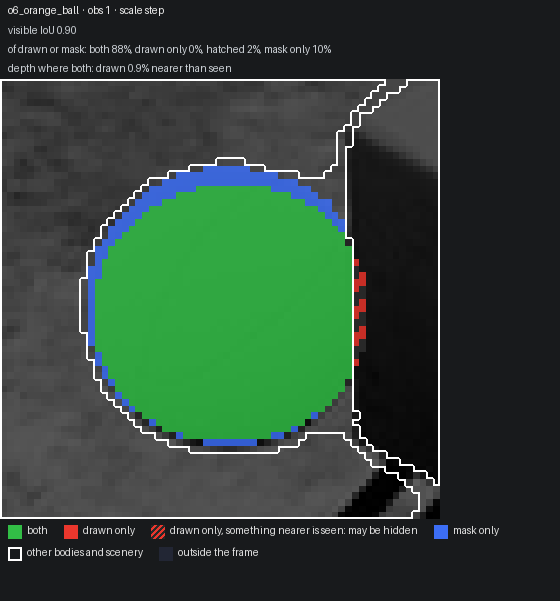}\\[4pt]
\includegraphics[width=0.32\textwidth]{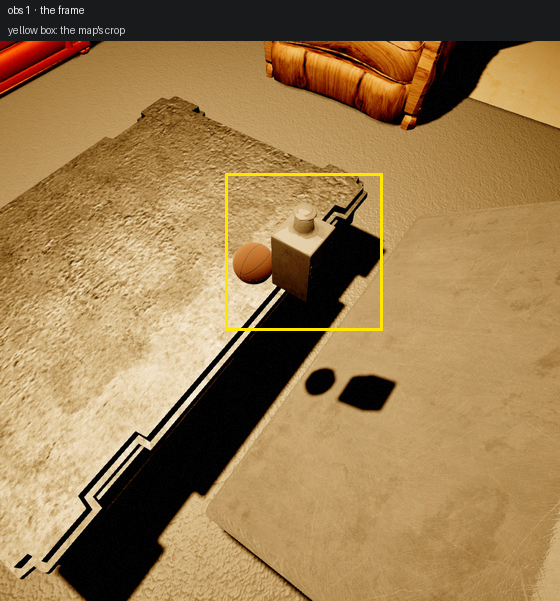}\hfill
\includegraphics[width=0.32\textwidth]{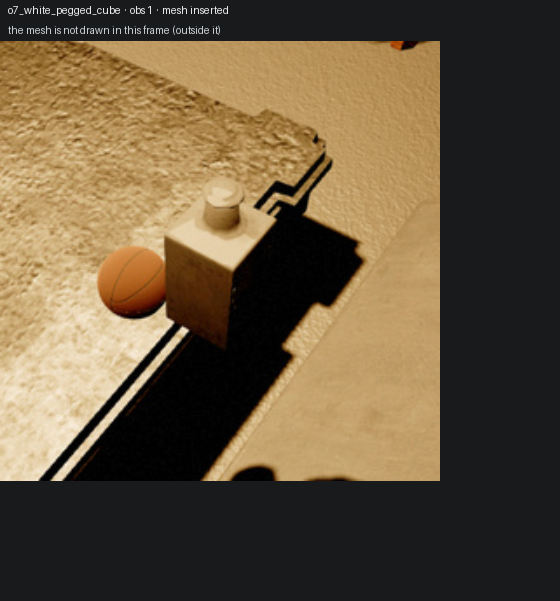}\hfill
\includegraphics[width=0.32\textwidth]{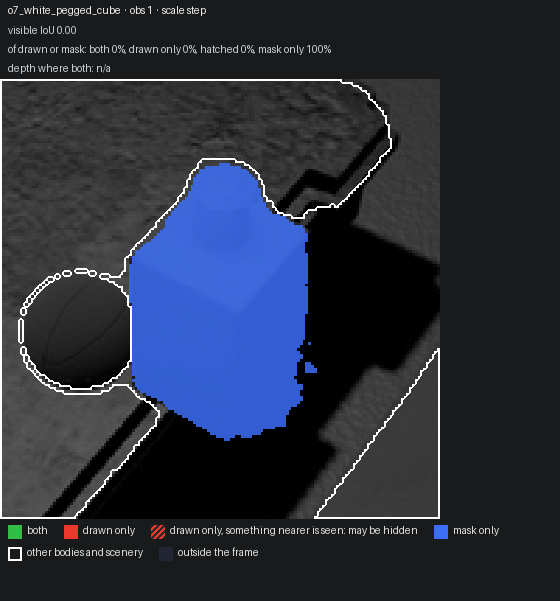}
\caption{\textbf{The images registration saves for each object,} here for two objects of PhysInOne 10 at their anchor frame. From left to right, they show the frame with a box around the region shown, the fitted mesh drawn in, and a map that colours each pixel green where the object is both rendered and observed, red where it is rendered only, and blue where it is observed only. The ball fits well, with a visible IoU of 0.90. The bottle's fit fails, with its mesh placed outside the frame and its mask entirely blue, which the agent finds in the session of \cref{app:example-session}.}
\label{fig:registration-looks}
\end{figure}

\paragraph{Object pose.} From the anchor frame used for scale estimation, $t^i_{\text{a}}$, each object is tracked outward in both directions. At each $t \in \mathcal{T}^i_{\text{vis}}$, with $t'$ the previously tracked frame and only object $i$ rendered, CMA-ES solves
\begin{equation*}
    (\tilde{\mathbf{p}}^i_t, \tilde{\mathbf{q}}^i_t) = \operatorname*{arg\,min}_{\mathbf{p}, \mathbf{q}}\; \mathcal{L}_{\text{pix}}(\tilde{s}^i, \mathbf{p}, \mathbf{q};\, t) + \lambda_{\text{track}}\, \mathcal{L}_{\text{pose}}(\mathbf{p}, \mathbf{q};\, t),
\end{equation*}
where the pose loss takes the pose at $t'$ as its target, so that it penalises large jumps between frames. The search starts from whichever of three guesses has the lowest loss: \textbf{(i)} the pose predicted from the previous frames at constant velocity, \textbf{(ii)} that prediction with its position moved to the coordinate-wise median of the object's observed points at $t$, and \textbf{(iii)} that prediction shifted across the image by as much as the centroid of $\mathbf{m}^i_t$ moved since $t'$, at the same depth. A static object takes one pose, the coordinate-wise median of its positions and the chordal mean of its orientations over $\mathcal{T}^i_{\text{vis}}$. The method reports, for every tracked frame, the visible IoU, the depth error, the loss, the angle turned since the previous frame and the guess the search started from, together with the mean and the worst IoU and the largest turn. It flags the runs of frames whose IoU falls below 0.8 times the anchor frame's, and saves the three images at the first and the worst frame of each run, for at most six frames.

\paragraph{Joint visual refinement.} Starting from the scales $\tilde{s}^i$ and poses $(\tilde{\mathbf{p}}^i_t, \tilde{\mathbf{q}}^i_t)$ found so far, and with the static surfaces fixed, Adam\suppcite{kingma2014adam} solves
\begin{equation*}
    \min_{\boldsymbol{\theta}}\; \mathcal{L}_{\text{pix}}(\boldsymbol{\theta};\, \Omega_{\text{vis}}) + \mathcal{L}_{\text{pose}}(\boldsymbol{\theta};\, \Omega_{\text{vis}}) + \frac{\lambda_{\text{pen}}}{|\mathcal{P}|} \sum_{(t, a, b) \in \mathcal{P}} h_t(a, b)^2,
    \qquad \boldsymbol{\theta} = \Big( \big\{\mathbf{p}^i_t, \mathbf{q}^i_t\big\}_{(t, i) \in \Omega_{\text{vis}}},\, \big\{s^i\big\}_i,\, \mathcal{C} \Big),
\end{equation*}
over every object's tracked frames, $\Omega_{\text{vis}} = \{(t, i) : t \in \mathcal{T}^i_{\text{vis}}\}$. That is, $\boldsymbol{\theta}$ holds a pose for each object in each frame where it is tracked, one scale per object, and the camera $\mathcal{C}$. The objects are rendered jointly (\cref{app:losses}). The pose loss serves as a continuity term between adjacent frames, with each pose's target the same object's pose at the previous frame. Here $h_t(a, b)$ is the depth of the deepest point of $a$ inside $b$, and $\mathcal{P}$ holds every frame $t$ with every pair of an object $a$ and another object or a static surface $b$. The camera's change is bounded (\cref{tab:a0}), and the parameters with the lowest loss are returned. The method reports the mean IoU and depth error before and after, each weighted term of the loss at the start and at the returned parameters, the mean step and turn of each object between adjacent frames and the deepest interpenetration, each object's scale factor and IoU, and the camera's correction.

\paragraph{Pose extrapolation.} For each body $i \in \mathcal{B}$, the method fits a Gaussian process with a Mat\'ern-3/2 kernel\suppcite{rasmussen2006gaussian} to each coordinate of its tracked positions $\mathbf{p}^i_t$ over $t \in \mathcal{T}^i_{\text{vis}}$, with scikit-learn's default hyperparameter settings\suppcite{pedregosa2011scikit}, fitted by maximising the marginal likelihood. In the remaining frames $\mathcal{T}^i_{\text{occ}} = \mathcal{T}_{\text{obs}} \setminus \mathcal{T}^i_{\text{vis}}$, its position is the posterior mean, which extrapolates where the object is outside the camera's view and fills where it is hidden, and its orientation is carried over from the nearest tracked frame. For each body, the method reports the frames it filled, the largest gap between a filled frame and a tracked one, the largest standard deviation of the posterior position at a filled frame, the fitted length scales, the IoU and depth error at the filled frames, and the filled frames in which the body is rendered but not observed.

\paragraph{Collision geometry.} $\mathcal{M}^i_{\text{col}}$ is a convex decomposition of $s^i \mathcal{M}^i$ by CoACD \cite{wei2022coacd}, whose concavity threshold sets how finely it splits the mesh. For efficiency, it keeps at most 32 convex pieces, each of at most 64 vertices. The method reports how many pieces each object has.

\paragraph{Gravity and scale.} The method takes gravity's direction to be $\hat{\mathbf{g}} = -\mathbf{n}$, against the fitted ground's normal, and fixes the world frame with $z$ along $-\hat{\mathbf{g}}$ and the origin on the ground plane. For the scale, the method follows an approach similar to GraviCap \cite{dabral2021gravicap}: a free fall in metres accelerates at $9.81\,\text{m/s}^2$, so measuring a fall's acceleration in the units of $\mathbf{Z}$ gives the factor that converts them to metres. It proceeds in three steps.
\begin{itemize}
    \item \textit{\uline{Free-fall segments}}: a run of frames $[t_0, t_1]$ is a candidate fall for a body $i$ of size $\ell^i$ when, at its tracked poses, $i$ is farther than $\gamma\, \ell^i$ from every other object and the ground; the run is cut where the centroid of $\mathbf{m}^i_t$ reverses direction with a jump, as at a bounce or catch, or barely moves, as at rest, and kept if it spans at least $N_{\text{fall}}$ frames;
    \item \textit{\uline{Fitting}}: over a fall, the body's position is modelled as a projectile,
    \begin{equation*}
        \mathbf{p}^i_t = \mathbf{p}^i_{t_0} + \mathbf{v}^i_{t_0} (t - t_0) + \tfrac{1}{2}\, \mathbf{a}\, (t - t_0)^2, \qquad t \in [t_0, t_1],
    \end{equation*}
    with its start position, start velocity and acceleration in the units of $\mathbf{Z}$. The fall is fitted twice, each time by CMA-ES, drawing the body along this path with its tracked orientations and scoring it on the mask term of $\mathcal{L}_{\text{pix}}$ alone. The first fit leaves the acceleration $\mathbf{a}$ unconstrained, as a test: it is kept only if $\angle(\mathbf{a}, \hat{\mathbf{g}}) \le \theta_{\text{max}}$, which rules out motions driven by more than gravity, such as sliding down a slope. The second fit holds the acceleration along gravity, $\mathbf{a} = g\, \hat{\mathbf{g}}$, which gives gravity's strength $g$. The fall is accepted if gravity alone explains the masks nearly as well as the unconstrained acceleration, which is checked as $\mathcal{L}_g \le \mathcal{L}_{\mathbf{a}} + \eta_{\text{fit}}$, with $\mathcal{L}_g$ and $\mathcal{L}_{\mathbf{a}}$ the two fits' losses and $\eta_{\text{fit}}$ a tolerance;
    \item \textit{\uline{Scale conversion}}: the world is multiplied by $\sigma = 9.81\,\text{m/s}^2 / \operatorname{median} g$ over the accepted falls, or by $\sigma = 1$ if there are none.
\end{itemize}
The method reports the direction of gravity, the factor $\sigma$ and how many falls it rests on, and for each candidate fall its frames, the angle between its unconstrained acceleration and $\hat{\mathbf{g}}$, both fits' losses, the strength $g$ and whether the fall was accepted.

\paragraph{Dynamics.} The method fits the bodies' initial states $\mathbf{x}_0$ and their free material parameters $\boldsymbol{\alpha}_{\text{free}}$ by single shooting, simulating each candidate from $t = 0$ with $F$, rendering it with $R$ and comparing it with the observations. By default, the free parameters are each body's mass, its sliding friction and its contact damping ratio; since only the ratios of masses affect the motion, masses are taken relative to the first body's. Every other material parameter keeps its default (\cref{tab:materials}), though the agent may choose to optimise any of them as well. CMA-ES solves
\begin{equation*}
    \min_{\mathbf{x}_0, \boldsymbol{\alpha}_{\text{free}}}\; \lambda_{\text{pix}}\, \mathcal{L}_{\text{pix}}(\mathbf{x}_0, \boldsymbol{\alpha}_{\text{free}};\, \mathcal{T}_{\text{obs}}) + \lambda_{\text{pose}}\, \mathcal{L}_{\text{pose}}(\mathbf{x}_0, \boldsymbol{\alpha}_{\text{free}};\, \mathcal{T}_{\text{obs}}),
\end{equation*}
where both losses are evaluated on the rollout $\mathbf{x}_t = F(\mathbf{x}_0;\, \mathcal{B}, \mathcal{G}, \boldsymbol{\beta}, t)$: the pixel loss on its rendering, with all objects rendered jointly, and the pose loss against the refined poses as targets. The method reports each body's starting speed, the loss at the start and at the end of the search, the share of candidates the simulator rejected as invalid, the material values found and those that ended at a bound, and the best loss per generation.

\subsection{The initial algorithm}
\label{app:a0}

\Cref{alg:a0} gives $A^0$ in terms of the methods of \cref{app:methods}, each taking the outputs of those before it, and \cref{tab:a0} lists the settings it uses. Lengths are in units of the median scene depth until the gravity method rescales the world to metres. $A^0$ declares no contacts, so it sets every scale by registration.

\begin{algorithm}[!htbp]
\caption{The initial algorithm $A^0$.}
\label{alg:a0}
\begin{algorithmic}[1]
\Require low-level features $\mathbf{Z}$
\Ensure scene $\mathcal{S}$ and camera $\mathcal{C}$
\State divide every depth $\mathbf{D}_t$ and camera position by $\operatorname{median}_{t, \mathbf{u}} \mathbf{D}_t(\mathbf{u})$ \Comment{the images are unchanged}
\State $\{\mathcal{H}^j\}_j \gets A_{\text{surf}}(\mathbf{Z})$ \Comment{static surfaces}
\For{each object $i$, static objects first}
    \State $(\tilde{s}^i, \tilde{\mathbf{p}}^i_{t^i_{\text{a}}}, \tilde{\mathbf{q}}^i_{t^i_{\text{a}}}) \gets A_{\text{scale}}(\mathbf{Z}, \tilde{\mathcal{M}}^i)$ \Comment{registration}
    \State $\{\tilde{\mathbf{p}}^i_t, \tilde{\mathbf{q}}^i_t\}_{t \in \mathcal{T}^i_{\text{vis}}} \gets A_{\text{pose}}(\mathbf{Z}, \tilde{\mathcal{M}}^i, \tilde{s}^i, \tilde{\mathbf{p}}^i_{t^i_{\text{a}}}, \tilde{\mathbf{q}}^i_{t^i_{\text{a}}})$ \Comment{a static object keeps one pose}
\EndFor
\State $(\{s^i, \mathbf{p}^i_t, \mathbf{q}^i_t\}, \mathcal{C}) \gets A_{\text{ref}}(\mathbf{Z}, \{\mathcal{H}^j\}, \{\tilde{s}^i, \tilde{\mathbf{p}}^i_t, \tilde{\mathbf{q}}^i_t\})$ \Comment{joint visual refinement}
\State $\{\mathbf{p}^i_t, \mathbf{q}^i_t\}_{t \in \mathcal{T}_{\text{obs}}} \gets A_{\text{ext}}(\{\mathbf{p}^i_t, \mathbf{q}^i_t\}_{t \in \mathcal{T}^i_{\text{vis}}})$ for each body $i$ \Comment{pose extrapolation}
\State $\mathcal{M}^i_{\text{col}} \gets A_{\text{col}}(\tilde{\mathcal{M}}^i, s^i)$ for each object $i$ \Comment{collision geometry}
\State $(\hat{\mathbf{g}}, \sigma) \gets A_{\text{grav}}(\mathbf{Z}, \{\mathcal{H}^j\}, \{\mathcal{M}^i_{\text{col}}, s^i, \mathbf{p}^i_t, \mathbf{q}^i_t\}, \mathcal{C})$ \Comment{gravity and scale}
\State multiply the world, the camera positions and every length found so far by $\sigma$ \Comment{to metres}
\State $(\{\mathbf{x}^i_0\}, \boldsymbol{\alpha}_{\text{free}}) \gets A_{\text{dyn}}(\mathbf{Z}, \{\mathcal{H}^j\}, \{\mathcal{M}^i_{\text{col}}, s^i, \mathbf{p}^i_t, \mathbf{q}^i_t\}, \mathcal{C}, \hat{\mathbf{g}})$ \Comment{dynamics}
\State \Return $\mathcal{S}$, gathering the meshes, collision geometry, scales, initial states and materials of the objects, the static surfaces and the global parameters, and the refined camera $\mathcal{C}$
\end{algorithmic}
\end{algorithm}

\begin{table}[!htbp]
\centering
\small
{\renewcommand{\arraystretch}{1.25}%
\begin{tabularx}{\linewidth}{|l|X|l|}
\hline
\textbf{Method} & \textbf{Setting} & \textbf{Value} \\
\hline
Pixel loss & mask and depth weights $\lambda_{\text{m}}$, $\lambda_{\text{d}}$ & 1, 5 \\
\cline{2-3}
 & occlusion margin $\epsilon$ & 0.02 \\
\hline
Static surfaces & RANSAC inlier threshold & 0.01 \\
\cline{2-3}
 & prism thickness $\tau$ & 0.01 \\
\hline
Object scale & CMA-ES population size & 64 \\
\cline{2-3}
 & max CMA-ES generations & 60 \\
\cline{2-3}
 & starts searched, of the 24 & best 4 \\
\cline{2-3}
 & search range: position, scale & half the object's size, factor 8 \\
\cline{2-3}
 & acceptance: visible IoU, depth error & $\geq 0.85$, $\leq 3\%$ \\
\hline
Object pose & CMA-ES population size & 64 \\
\cline{2-3}
 & max CMA-ES generations per frame & 30 \\
\cline{2-3}
 & pose loss weight $\lambda_{\text{track}}$ & 1 \\
\cline{2-3}
 & $\lambda^i_{\text{p},t}$, $\lambda^i_{\text{q},t}$ & $1/(\ell^i)^2$, 0.1 \\
\cline{2-3}
 & smallest mask tracked (smaller: extrapolated) & 200\,px \\
\hline
Joint refinement & max Adam steps & 500 \\
\cline{2-3}
 & steps without improvement before stopping & 100 \\
\cline{2-3}
 & $\lambda^i_{\text{p},t}$ & 0.125 \\
\cline{2-3}
 & $\lambda^i_{\text{q},t}$: orientation term's start, relative to the mask term & 0.005 \\
\cline{2-3}
 & interpenetration weight $\lambda_{\text{pen}}$ & 5000 \\
\cline{2-3}
 & camera bounds: shift, turn, focal length & 0.01, 0.04\,rad, factor 1.15 \\
\hline
Pose extrapolation & kernel & Mat\'ern-3/2 \\
\cline{2-3}
 & hyperparameters & scikit-learn defaults, fitted \\
\hline
Collision geometry & CoACD concavity threshold & 0.2 \\
\hline
Gravity and scale & shortest fall $N_{\text{fall}}$, clearance $\gamma$ & 5 frames, 0.05 \\
\cline{2-3}
 & fit tolerance $\eta_{\text{fit}}$, largest tilt $\theta_{\text{max}}$ & 0.02, $30^\circ$ \\
\cline{2-3}
 & CMA-ES population size & 64 \\
\cline{2-3}
 & CMA-ES generations & 120 \\
\hline
Dynamics & CMA-ES population size & 64 \\
\cline{2-3}
 & CMA-ES generations & 300 \\
\cline{2-3}
 & free material parameters $\boldsymbol{\alpha}_{\text{free}}$ & mass, sliding friction, damping ratio \\
\cline{2-3}
 & loss weights $\lambda_{\text{pix}}$, $\lambda_{\text{pose}}$ & 1, 0.1 \\
\cline{2-3}
 & $\lambda^i_{\text{p},t}$, $\lambda^i_{\text{q},t}$ & $1/(\ell^i)^2$, 1 (0 if round) \\
\cline{2-3}
 & observations rendered & every 4th, half resolution \\
\cline{2-3}
 & loss of an invalid candidate & $10^6$ \\
\hline
\end{tabularx}}
\caption{\textbf{The settings of $A^0$.} Lengths before the gravity method are in units of the median scene depth, and $\ell^i$ is the size of object $i$. Each is a default the agent may change.}
\label{tab:a0}
\end{table}

\section{Low-level visual feature extraction}
\label{app:features}

This section describes how we estimate the low-level visual features of \cref{eq:low-level},
\begin{equation*}
    \mathbf{Z} = \Big( \big\{\tilde{\mathcal{M}}^j, \mathbf{m}^j\big\}_{j \in \mathcal{B} \cup \mathcal{G}},\, \tilde{\mathbf{K}},\, \big\{\mathbf{D}_t,\, [\tilde{\mathbf{R}}^c_t \mid \tilde{\mathbf{p}}^c_t]\big\}_{t \in \mathcal{T}_{\text{obs}}} \Big),
\end{equation*}
from the video alone, without access to any ground truth. Pre-trained models, none of them fine-tuned, estimate the geometry and cameras, identify and segment the assets of the scene, and generate and select a mesh for each object. Throughout, the vision-language model (VLM) is Qwen3.8 Flash-Next~\cite{qiu2026qwen38next}, the same model that drives the agent.

\paragraph{Geometry and cameras.} VGGT-Omega\suppcite{wang2026vggtomega} runs on all frames of the clip jointly at 512\,px and gives the depth maps $\mathbf{D}_t$, the intrinsics $\tilde{\mathbf{K}}$ and the extrinsics $[\tilde{\mathbf{R}}^c_t \mid \tilde{\mathbf{p}}^c_t]$, resampled to the input resolution and in the model's own, unknown scale, together with a per-pixel depth confidence. Because estimated depth blurs across object boundaries, we remove the depth within 2\,px of the edge of any asset's mask.

\paragraph{Assets and their masks.} Following recent work that pairs a VLM with SAM~3 for referring video object segmentation\suppcite{he2026mevis}, the assets are identified and segmented keyframe-first:
\begin{enumerate}
    \item \textit{\uline{Inventory}}: shown 16 frames spaced evenly over the clip, the VLM lists every asset the simulation needs as an individual instance: exactly one ground, the surface on which everything rests, and every other object, whether or not it moves. For each, it gives a short noun phrase, a one-line description that singles out this instance, and a keyframe where the asset is seen most fully;
    \item \textit{\uline{Grounding}}: SAM~3 Agent~\cite{carion2026sam} segments each asset on its keyframe from its description, with the VLM proposing noun phrases to SAM~3 and checking the returned masks;
    \item \textit{\uline{Tracking}}: the SAM~3 tracker propagates each mask forwards and backwards from its keyframe, giving the masks $\mathbf{m}^j_t$ for every $t \in \mathcal{T}_{\text{obs}}$;
    \item \textit{\uline{Self-refinement}}: an empty track, or two tracks that overlap with an IoU above 0.5 over the clip, sends the asset back to the VLM for a more specific description and a new keyframe. The VLM also checks each track on 8 frames, with the tracked region outlined, for whether it covers the whole asset and nothing else, and a track that fails is segmented again. Assets whose tracks stay empty are discarded;
    \item \textit{\uline{Motion classification}}: each object is classified as dynamic if the centroid of its mask moves by more than half the square root of the mask's median area from where it starts, and as static otherwise.
\end{enumerate}
Dynamic objects form $\mathcal{B}$. Static objects, such as ramps, platforms and tables, join $\mathcal{G}$ with their mesh, and the ground joins $\mathcal{G}$ with its mask only.

\paragraph{Mesh generation.} SAM~3D Objects~\cite{chen2026sam} generates each object's mesh from a single frame, given with the object's mask as its alpha channel. That frame is the one with the largest mask among those where the mask is clear of the image border and at most 5\% of its outline is occluded; failing any, the one maximising the mask's area times the share of its outline not occluded. SAM~3D's output varies with its random seed, particularly for objects partly occluded or seen from one side, so it generates 10 candidate meshes per object.

\begin{figure*}[!htbp]
\centering
\includegraphics[width=\textwidth]{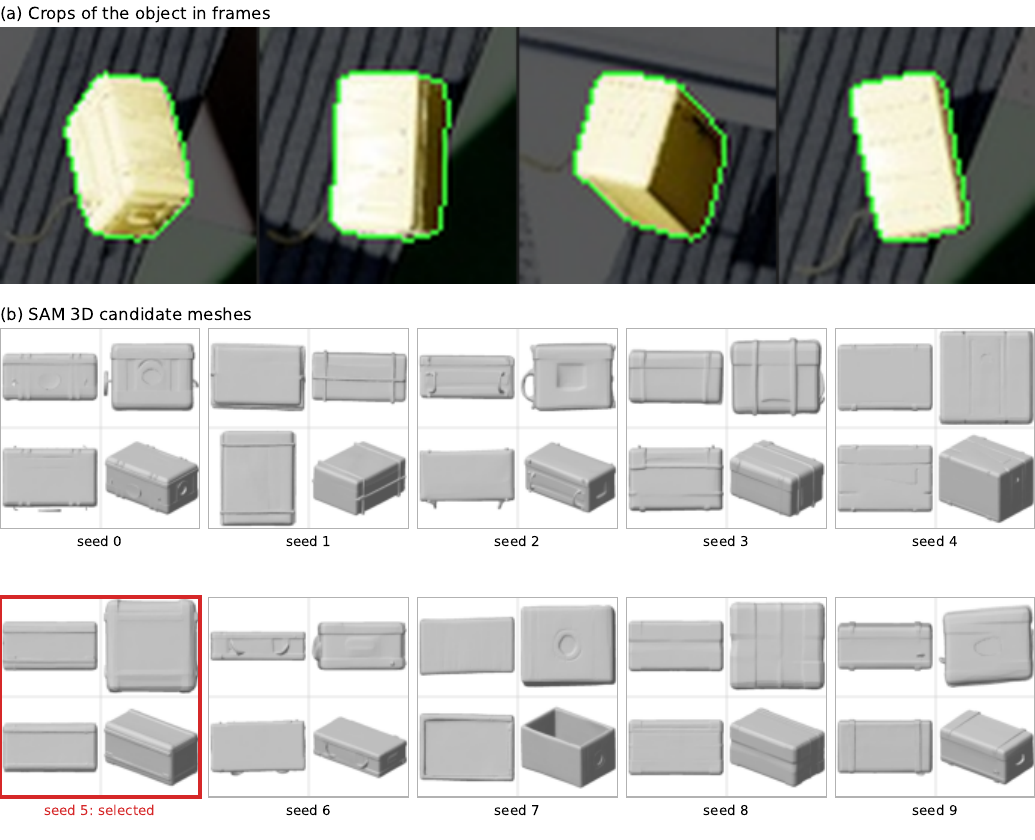}
\caption{\textbf{Mesh selection for one object,} a suitcase sliding down a ramp in PhysInOne 6. (a) Crops of the object in frames, with the object outlined and the rest of each frame dimmed. (b) SAM~3D candidate meshes, each rendered untextured from four fixed directions. The VLM selects seed 5.}
\label{fig:mesh-selection}
\end{figure*}

\paragraph{Mesh selection.} The VLM chooses among the candidates by comparing images (\cref{fig:mesh-selection}). It is shown up to four crops of the object around its mask, from the generation frame and from the frames farthest from it in time where the mask covers at least half its generation area, together with each candidate rendered from four fixed directions. It names the candidate that best matches the object's shape regardless of orientation, and that mesh, centred and scaled uniformly to fit the cube $[-1, 1]^3$, becomes $\tilde{\mathcal{M}}^j$.

\paragraph{Mesh repair.} SAM~3D often returns thin shells, with inward-facing inner surfaces and small holes, which give a wrong volume and a poor convex decomposition. We fill small holes, drop closed surfaces that lie inside another, and rebuild any mesh that is still not closed from a voxelisation of its interior.

\paragraph{Matching for evaluation.} For evaluation only, the assets are matched one to one to the ground-truth objects by the IoU of their masks over the clip, requiring an IoU of at least 0.5.

\paragraph{Accuracy.} \Cref{tab:frontend} measures the front end against the ground truth on the 286 objects that move more than 0.2 of their size from where they start in the 100 evaluation videos. On CLEVRER and Physion++, nearly every such object is found and classified dynamic. On PhysInOne, 23\% are missed, all in 10 of its 34 videos. Where an object is found, its masks, mesh and depth are close to the truth.

\begin{figure*}[!htbp]
\centering
\includegraphics[width=\textwidth]{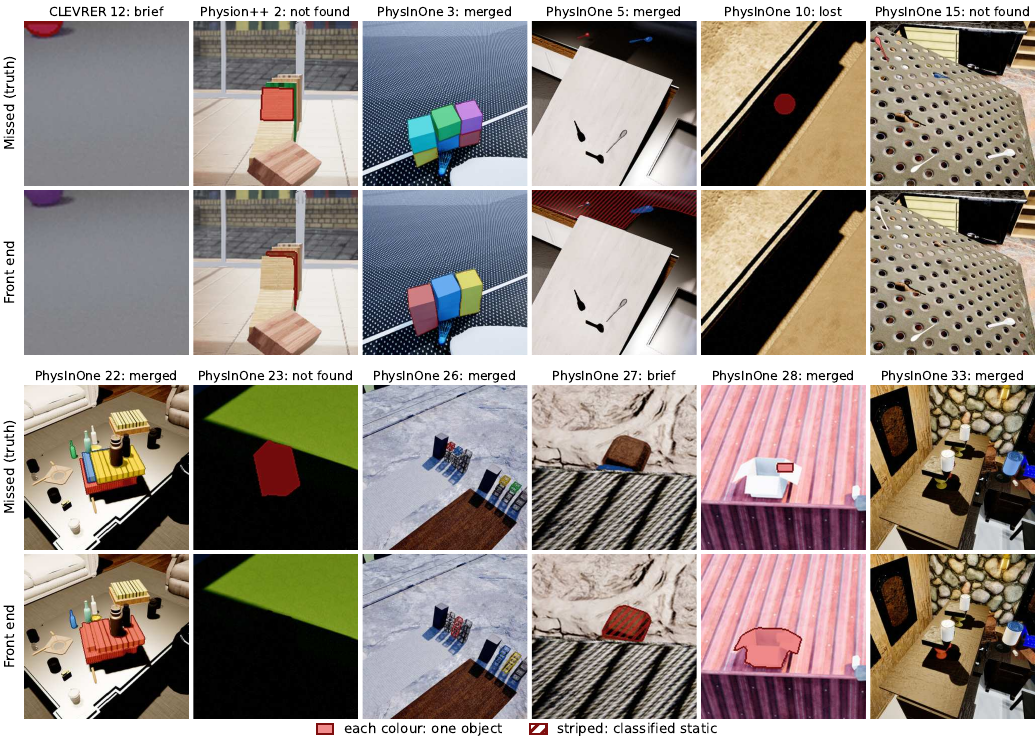}
\caption{\textbf{The moving objects the front end misses,} in every video where it misses one. For each video, one observation with the missed objects' true masks (top), and the front end's objects that overlap them (bottom), striped if classified static. Each object has its own colour, not matched between the rows. \emph{Merged}: one object of the front end covers several true objects, or a true object and a static one. \emph{Not found}: no object covers it. \emph{Lost}: it is tracked, then lost. \emph{Brief}: it is in view only for a few observations or at the image's edge.}
\label{fig:frontend-missed}
\end{figure*}

\paragraph{Missed objects.} A true object counts as missed when no object of the front end matches it, that is, reaches a mask IoU of 0.5 over the clip under a one-to-one assignment. Of the 29 moving objects missed, 27 are in PhysInOne, and \cref{fig:frontend-missed} shows each video where one is missed. They fall into four kinds:
\begin{itemize}
    \item \textit{\uline{Merged}}: one object of the front end covers several true objects, so that none of them matches (17 objects). A stack of six boxes is found as three blocks (PhysInOne 3), a row of three books as one (22) and two spoons as one (5); a small box is found as part of the open box it lies in (28), and a cup as part of the stand it stands on (33). In PhysInOne 26, the four blocks knocked out of a wall are covered by objects that each span several blocks, classified static;
    \item \textit{\uline{Not found}}: no object of the front end covers them (4 objects): two spoons on a perforated board (PhysInOne 15), a dark filing box in shadow (23), and a block in front of a stack of blocks (Physion++ 2);
    \item \textit{\uline{Lost}}: the golf ball of PhysInOne 10 is tracked with an IoU above 0.9 for its first 18 observations, then drops into a gap where the image is black;
    \item \textit{\uline{Brief}}: objects in view for only a few observations or only at the image's edge (5 objects): three boxes of PhysInOne 27, each in view for 2 to 11 observations, and its ball, mostly outside the image, and the sphere of CLEVRER 12, which enters at a corner in the last 7 observations.
\end{itemize}
Merging is thus the main cause: the front end segments touching groups of similar objects into fewer objects than they hold. The agent cannot recover a missed object, since it only sees the objects the front end gives it (\cref{app:failures}).

\begin{table}[!htbp]
\centering
\small
{\renewcommand{\arraystretch}{1.25}%
\begin{tabular}{|l|c|c|c|c|c|c|c|}
\hline
& & \multicolumn{3}{c|}{\textbf{Moving objects (\%)}} & \multicolumn{3}{c|}{\textbf{Found objects, median}} \\
\cline{3-5} \cline{6-8}
\textbf{Dataset} & \textbf{Objects} & \textbf{Dynamic} & \textbf{Static} & \textbf{Missed} & \textbf{Mask IoU} & \textbf{Mesh F@2\%} & \textbf{Depth error} \\
\hline
CLEVRER & 120 & 92 & 8 & 1 & 0.92 & 1.00 & 0.13 \\
\hline
Physion++ & 48 & 92 & 6 & 2 & 0.97 & 0.78 & 0.09 \\
\hline
PhysInOne & 118 & 70 & 7 & 23 & 0.96 & 0.88 & 0.28 \\
\hline
All & 286 & 83 & 7 & 10 & 0.94 & 0.93 & 0.18 \\
\hline
\end{tabular}}
\caption{\textbf{Accuracy of the front end on the objects that move,} those that move more than 0.2 of their size from where they start. Dynamic: found and classified dynamic. Static: found but classified static. Missed: matched to no object of the front end. Mask IoU: the track against the true mask over the clip. Mesh F@2\%: the F-score of the selected mesh's surface against the true one at 2\% of the true mesh's diagonal, after aligning both at unit size. Depth error: the median absolute error of the depth over the object's true mask, after one scale per video, in object sizes.}
\label{tab:frontend}
\end{table}

\section{Datasets}
\label{app:datasets}

\subsection{Video selection}
\label{app:selection}

Each dataset contributes to the testbed through the same two steps. We first restrict the dataset to a pool of suitable videos, then keep the 33 or 34 most varied videos of the pool. Development of \ours{} used a separate set of 10 videos per dataset, none of which appears in the testbed.

\begin{figure*}[t]
\centering
\includegraphics[width=\textwidth]{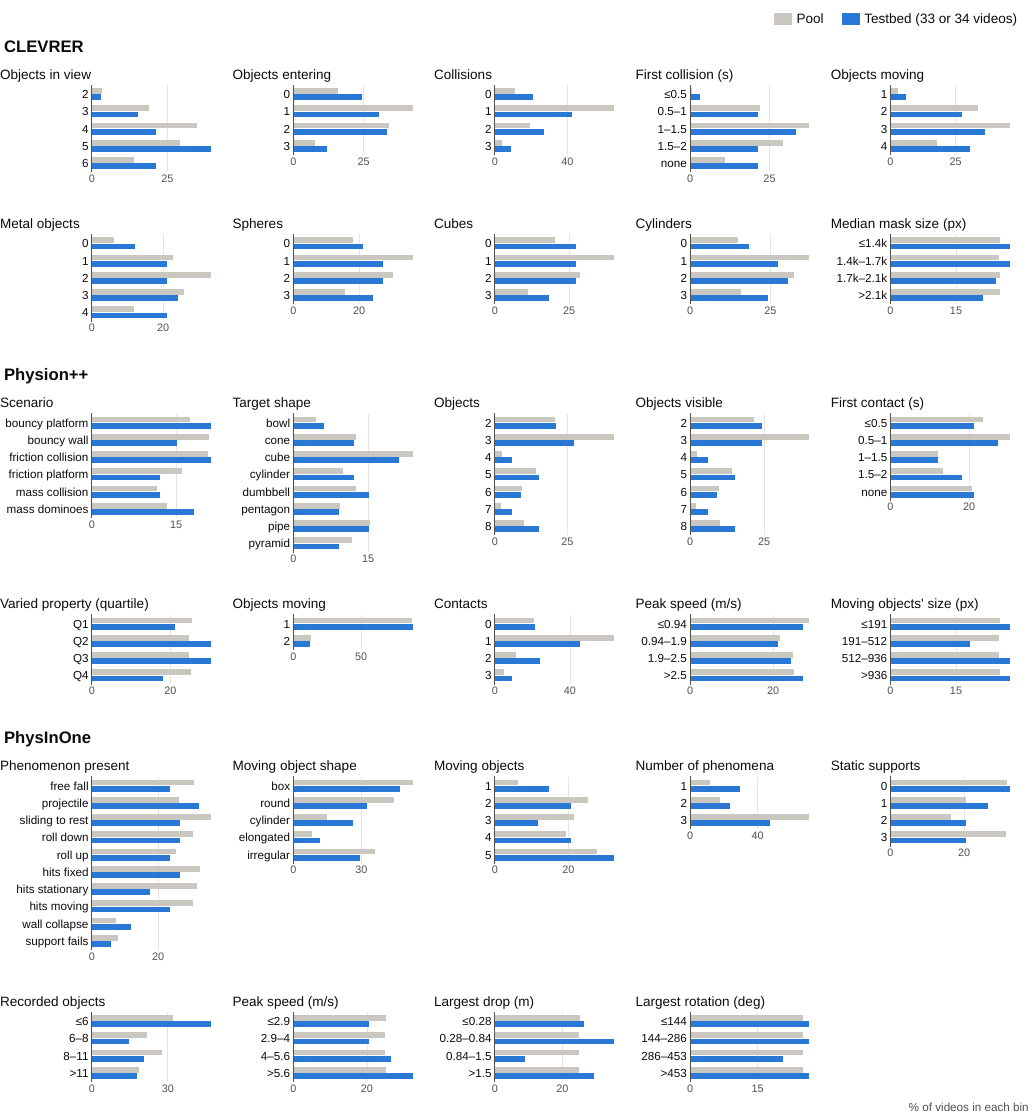}
\caption{\textbf{The testbed is deliberately more varied than each pool.} Each panel is one of the descriptors used for selection, and shows the share of videos in each bin, for the pool and for the testbed. Continuous descriptors are binned at the pool's quartiles and labelled by their value ranges, so the pool's bars are equal there.}
\label{fig:selection-balance}
\end{figure*}

\paragraph{Diverse selection.} Each video is described by a few descriptors, such as the number of moving objects, the peak speed or the background, with continuous quantities divided into bins. From each pool, we select the 33 or 34 videos that together cover the most bins, a maximum-coverage problem\suppcite{nemhauser1978analysis} that we solve exactly as an integer program; among equally covering subsets, we prefer the one that spreads its videos most evenly across the bins. Because rare values count as much as common ones, the testbed is deliberately more varied than the datasets rather than representative of them. \Cref{fig:selection-balance} compares the testbed with each pool.

\paragraph{CLEVRER.} We draw from the 5,000 videos of the validation split of CLEVRER~\cite{yi2019clevrer}, since the test split has no 3D annotations, and exclude no videos. The 14 descriptors, computed over the first 2\,s of each video, cover the objects in view, entering and leaving, the number of collisions and the time of the first, the counts of each shape and of metal objects, the number of moving objects, the median mask size, and the share of masks that are missing or mislabelled.

\paragraph{Physion++.} Similarly, we draw from the 746 test trials of the six rigid-body scenarios of Physion++~\cite{tung_physion_nodate}. Beyond the scenario, the descriptors cover the varied physical property, the scene configuration, the shape of the target, the numbers of visible and moving objects, the number of contacts and the time of the first, the peak speed, and the apparent size of the moving objects.

\paragraph{PhysInOne.} Of the 153,810 scenes reported by PhysInOne~\cite{zhou_physinone_2026}, only the 122,988 of the training split are released with rendered ground truth, so we select from this split. Within it, we first keep the 6,980 scenes whose labelled phenomena all involve free rigid bodies under gravity and contact alone: free fall, oblique projection, sliding to rest, rolling up and down slopes, collisions with fixed, stationary and moving objects, the collapse of block walls and the failure of stick supports. Finally, we keep the 4,188 of these whose metadata records object trajectories and lists no objects marked as interactable or breakable, which can have movable parts or come apart, and these scenes form the pool.

From this pool, we select the 34 most varied scenes, on descriptors covering the phenomena, the number and shapes of moving objects, the static supports, the background, the type of ground, the number of recorded objects, the peak speed, the largest drop and the largest rotation. Each selected scene is then re-simulated to obtain reliable ground truth, as described below.

\subsection{Ground truth}
\label{app:ground-truth}

For every video, the ground truth consists of each object's pose, velocity and size over the whole clip, the camera, per-frame masks and the list of collisions. All of these use the physics clock of the underlying simulation rather than the frame rate at which the video is encoded, so that reconstructions simulated in real units can be compared with the truth directly. Every clip is observed at 35.7 frames per second of physics time, one frame per 28\,ms, for up to 2\,s. The ground-truth masks and depth serve evaluation and the exact-input experiment (\cref{app:exact}); otherwise $\mathbf{Z}$ is estimated from the video (\cref{app:features}).

\paragraph{CLEVRER.} Object poses come from the official annotations of the validation split, with velocities taken as finite differences of the positions. Each object is represented by the corresponding primitive, with a half-extent of 0.2\,m. Although CLEVRER does not publish a camera, all of its videos share one, which we place 5\,m from the origin at $30^\circ$ elevation with a focal length of 525\,px. As a check, fitting a camera freely to 26,179 annotated positions and the centroids of their masks recovers these values to within 1\,px of focal length and 6\,mm of position. The masks and depth maps are then the true geometry rendered through this camera.

\paragraph{Physion++.} Each trial records the meshes, scales, poses, masses, friction coefficients and camera of the scene. Objects lighter than the 500\,kg scenery, or that travel more than 1\,cm, are treated as rigid bodies and the remainder as static surfaces. Since the released videos are 256\,px and come without depth, we draw each trial again in TDW\suppcite{gan2020threedworld} at 560\,px from its record, placing every object where the record puts it in each frame and viewing it through the recorded camera, with the visual materials, which the record omits, chosen to best match the released video. The input video, masks and depth all come from this render. Each clip starts on the frame of the trial's scripted push, so that the push becomes part of the initial velocity, and ends no later than the first appearance of the curtain that resets the scene.

\paragraph{PhysInOne.} The recorded trajectories of PhysInOne cannot serve as ground truth, because the time between frames varies within a clip and objects stop and restart in mid-air in some scenes. We therefore simulate each selected scene again in MuJoCo with a 1\,ms step, keeping the meshes, collision geometry, masses, materials and cameras of the original scene. The simulation starts from the poses of the first frame. Thrown objects take their direction and spin from the first frames of the recording, with speeds fitted to the recorded path, while objects at rest are separated from anything they overlap and allowed to settle before the clip begins. The purpose of this step is a physically self-consistent scene rather than an exact match to the recording. From the resulting motion, we replay each scene in its original Unreal level to produce the input video, with the level's textures and lighting, and render the masks and depth directly from the simulated geometry.

\section{Evaluation metrics}
\label{app:metrics}
\paragraph{Matching and alignment.} The moving objects of $\mathbf{Z}$ are matched to the ground truth by the overlap of their masks over the clip (\cref{app:features}). A reconstruction has its own world frame and need not have metric scale, so we compare it with the truth through the camera at the first observation. The reconstructed and the true object centres are each expressed in their own camera's coordinates, and one scale factor $k$ is fitted by least squares so that the reconstructed centres best overlap the true ones at $t = 0$. Every reconstructed position in the clip is then scaled by $k$ in camera coordinates and placed in the true world through the true camera,
\begin{equation*}
    \mathbf{x} \mapsto [\mathbf{R}^c_0 \mid \mathbf{p}^c_0]^{-1} \big( k\, [\hat{\mathbf{R}}^c_0 \mid \hat{\mathbf{p}}^c_0]\, \mathbf{x} \big),
\end{equation*}
where $[\hat{\mathbf{R}}^c_0 \mid \hat{\mathbf{p}}^c_0]$ and $[\mathbf{R}^c_0 \mid \mathbf{p}^c_0]$ are the reconstructed and true extrinsics.

\paragraph{Metrics.} Each length is divided by the object's size $\ell^i$, the largest extent of its true mesh, and each metric is taken over the observations of the clip and the moving objects:
\begin{itemize}
    \item \textit{\uline{Position}}: the RMSE of the object centres;
    \item \textit{\uline{Depth}}: the RMSE of the component of the position error along the true camera's optical axis;
    \item \textit{\uline{Velocity}}: the RMSE of the linear velocities;
    \item \textit{\uline{Scale}}: the relative error of the objects' sizes after alignment, $\frac{1}{|\mathcal{B}|} \sum_{i \in \mathcal{B}} \big| k\, \hat{\ell}^i / \ell^i - 1 \big|$, where $\hat{\ell}^i$ is the largest extent of the reconstructed mesh $s^i \tilde{\mathcal{M}}^i$;
    \item \textit{\uline{Chamfer distance}}: between the true mesh at the true pose and the reconstruction's own mesh at its pose, so that it also counts errors of the generated shape. Each surface is sampled at 2000 points, and the distance is the mean of the two directed mean nearest-neighbour distances between the samples, averaged over the observations and objects;
    \item \textit{\uline{Collision F1}}: simulated and true collisions, each the onset of contact between two objects closer than 1\,cm, at least one of them moving and neither of them the ground, are matched one to one by the pair of objects involved, earliest first, whatever their timing;
    \item \textit{\uline{Mask IoU}}: the IoU of each object's rendered and true masks in each observation, averaged over the observations and objects. Rendered pixels where the truth shows another object, other than the ground, are not counted against the object, since it may be hidden there, and observations where neither mask shows the object are skipped.
\end{itemize}
\Cref{tab:results-full} adds three further metrics:
\begin{itemize}
    \item \textit{\uline{Collision F1 within 0.5\,s}}: as collision F1, but a pair of collisions is matched only if their times differ by at most 0.5\,s;
    \item \textit{\uline{ASSD}}: the average symmetric surface distance\suppcite{heimann2009comparison} between the boundaries $\partial\hat{\mathbf{m}}^i_t$ and $\partial\mathbf{m}^i_t$ of each object's rendered and true masks,
    \begin{equation*}
        \mathrm{ASSD} = \frac{\sum_{\mathbf{u} \in \partial\hat{\mathbf{m}}^i_t} d(\mathbf{u}, \partial\mathbf{m}^i_t) + \sum_{\mathbf{u} \in \partial\mathbf{m}^i_t} d(\mathbf{u}, \partial\hat{\mathbf{m}}^i_t)}{|\partial\hat{\mathbf{m}}^i_t| + |\partial\mathbf{m}^i_t|},
    \end{equation*}
    with $d(\mathbf{u}, \partial)$ the distance in pixels from $\mathbf{u}$ to the nearest pixel of $\partial$, averaged over the observations and objects where both masks are non-empty, with hidden pixels left out as for mask IoU;
    \item \textit{\uline{Mask F1 at an IoU of 0.75}}: each object in each observation counts as a true positive if its mask IoU is at least 0.75, and otherwise as a false positive if it is rendered and a false negative if it is seen.
\end{itemize}
Each metric is computed per video, and the tables report its median over the videos with a result, except collision F1, which is taken over the videos with true collisions and counts a missing result as 0.

\paragraph{Speed.} The speed in \cref{tab:ablations} is the median time a method takes to reach a target score, set for each video in three steps: \textbf{(i)} the median is taken of the six methods' best scores on the video; \textbf{(ii)} the target is $A^0$'s score plus 90\% of the way from it to that median; \textbf{(iii)} a method's time on the video is the minute at which its best score so far first reaches the target, or 30, the length of a session, if it never does. The speed is the median of these times over the videos. In \cref{fig:anytime}, a video on which $A^0$ found no result counts as 0 for $A^0$'s mask IoU, and is left out of the error ratios, which would have nothing to divide by.

\section{Additional analysis}
\label{app:analysis}

\subsection{Results per dataset}
\label{app:results}

\Cref{tab:results-full} splits the results by dataset. Besides the metrics of the main paper, it reports collision F1 with collisions matched only within 0.5\,s of each other, the average symmetric surface distance (ASSD) between rendered and true mask boundaries, and mask F1 at an IoU threshold of 0.75, with each method's mean rank over them.

\begin{table*}[!htbp]
\centering
\resizebox{\textwidth}{!}{{\renewcommand{\arraystretch}{1.25}%
\begin{tabular}{|l|c|c|c|c|c|c|c|c|c|c|c|}
\hline
& \multicolumn{5}{c|}{\textbf{Single objects, 3D}} & \multicolumn{1}{c|}{\textbf{Pairs}} & \multicolumn{1}{c|}{\textbf{2D}} & \multicolumn{3}{c|}{\textbf{Further metrics}} & \\
\cline{2-6} \cline{7-7} \cline{8-8} \cline{9-11}
\textbf{Method} & \textbf{Pos. $\downarrow$} & \textbf{Depth $\downarrow$} & \textbf{Vel. $\downarrow$} & \textbf{Scale $\downarrow$} & \textbf{Chamfer $\downarrow$} & \textbf{Coll.\ F1 $\uparrow$} & \textbf{IoU $\uparrow$} & \textbf{@0.5\,s $\uparrow$} & \textbf{ASSD $\downarrow$} & \textbf{F1@.75 $\uparrow$} & \textbf{Rank $\downarrow$} \\
\hline
\multicolumn{12}{|l|}{\textbf{CLEVRER}} \\
\hline
$A^0$, run once & 1.80 & 0.84 & 1.85 & 0.061 & 1.14 & \textbf{0.67} & 0.48 & \textbf{0.67} & 14.7 & 0.36 & 2.2 \\
\hline
Video-only agent & 2.94 & 1.53 & 1.81 & 0.280 & 2.12 & \textbf{0.67} & 0.42 & \textbf{0.67} & 13.7 & 0.20 & 2.6 \\
\hline
\ours{} & \textbf{0.96} & \textbf{0.49} & \textbf{1.25} & \textbf{0.052} & \textbf{0.52} & \textbf{0.67} & \textbf{0.64} & \textbf{0.67} & \textbf{6.9} & \textbf{0.59} & \textbf{1.2} \\
\hline
\multicolumn{12}{|l|}{\textbf{Physion++}} \\
\hline
$A^0$, run once & 2.26 & 0.34 & 3.90 & 0.153 & 1.63 & 0.58 & 0.26 & 0.58 & 12.4 & 0.00 & 2.5 \\
\hline
Video-only agent & 1.69 & 0.86 & 3.81 & 0.219 & 1.08 & \textbf{0.67} & 0.16 & \textbf{0.67} & 20.0 & 0.00 & 2.4 \\
\hline
\ours{} & \textbf{0.91} & \textbf{0.27} & \textbf{1.67} & \textbf{0.103} & \textbf{0.43} & \textbf{0.67} & \textbf{0.62} & \textbf{0.67} & \textbf{6.7} & \textbf{0.17} & \textbf{1.1} \\
\hline
\multicolumn{12}{|l|}{\textbf{PhysInOne}} \\
\hline
$A^0$, run once & 1.64 & \underline{0.62} & 4.43 & 0.220 & 1.12 & 0.17 & 0.37 & 0.00 & 13.4 & 0.14 & 5.3 \\
\hline
Video-only agent & 2.54 & 1.05 & 3.51 & 0.357 & 2.01 & 0.00 & 0.14 & 0.00 & 41.1 & 0.00 & 7.0 \\
\hline
w/o $\mathcal{A}$, structure & 2.04 & 0.88 & 3.84 & 0.327 & 1.38 & 0.17 & 0.44 & 0.00 & 15.2 & \underline{0.28} & 5.4 \\
\hline
w/o $\mathcal{A}$ & 3.11 & 1.59 & 5.49 & 0.650 & 3.00 & 0.00 & 0.26 & 0.00 & 32.2 & 0.11 & 7.5 \\
\hline
w/o $\mathcal{E}$, $f$ & 1.34 & \underline{0.62} & 3.57 & 0.209 & 1.04 & \textbf{0.40} & 0.43 & 0.07 & 12.6 & 0.25 & 3.7 \\
\hline
w/o $f$ & \underline{1.15} & \textbf{0.45} & \underline{3.27} & 0.218 & 0.86 & \underline{0.31} & \underline{0.54} & \textbf{0.20} & \underline{9.5} & 0.25 & \underline{2.5} \\
\hline
w/o $\mathcal{E}$ & \textbf{1.10} & 0.71 & \textbf{3.14} & \underline{0.204} & \underline{0.78} & 0.25 & 0.51 & \underline{0.15} & 11.1 & 0.26 & 2.6 \\
\hline
\ours{} & \textbf{1.10} & 0.63 & 3.28 & \textbf{0.163} & \textbf{0.72} & 0.22 & \textbf{0.56} & \underline{0.15} & \textbf{7.8} & \textbf{0.37} & \textbf{2.0} \\
\hline
\end{tabular}}
}
\caption{\textbf{Every metric, per dataset.} The rows and the first seven metrics are those of \cref{tab:baselines,tab:ablations}, split by dataset, with the ablations on PhysInOne only. Medians over each dataset's evaluation videos; collision F1 is over the videos with true collisions. Further metrics: collision F1 within 0.5\,s, ASSD between rendered and true mask boundaries in pixels, and mask F1 at an IoU threshold of 0.75. Rank is each row's mean rank over the 10 metrics within its dataset. Best in bold, runner-up underlined, within each dataset.}
\label{tab:results-full}
\end{table*}

\FloatBarrier

\subsection{Collision accuracy}
\label{app:contacts-ground}

\begin{figure*}[!htbp]
\centering
\includegraphics[width=\textwidth]{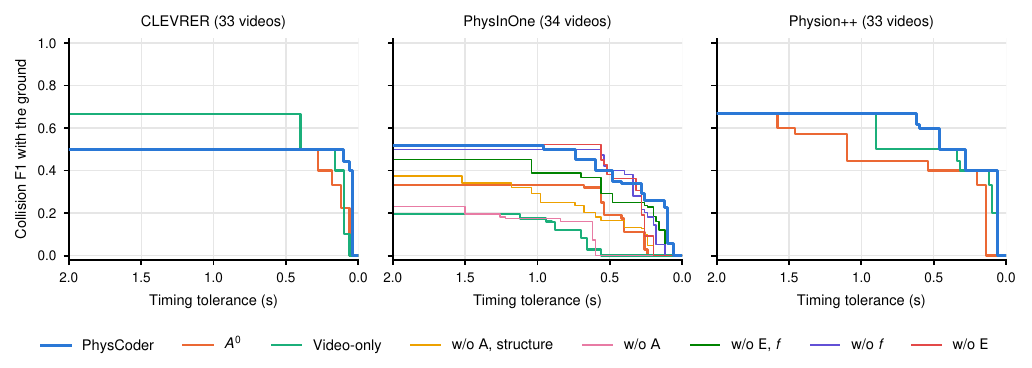}
\caption{\textbf{Collision F1 with the ground counted, against the timing tolerance,} from 2\,s down to 0, per dataset. Each curve is the median over the dataset's evaluation videos.}
\label{fig:contacts-ground}
\end{figure*}

Collision F1 in \cref{tab:baselines,tab:ablations} counts contacts between two objects, at least one of them moving, and leaves out the ground, on which most objects land, bounce or come to rest. Here we count the ground too: the onset of contact between a moving object and the ground is a collision, for the ground truth and the reconstruction alike. For the ground truth, these onsets are read from the true poses with the same rule as the other collisions, and for a reconstruction, from its own ground plane. \Cref{fig:contacts-ground} shows the resulting F1 as the timing tolerance shrinks from 2\,s to 0, and \cref{tab:contacts-ground} gives it at five tolerances, with the area under each curve (AUC) as a share of the whole. Medians are over every evaluation video of each dataset, and a video without true contacts scores 1 if the reconstruction predicts none.

With the ground counted, \ours{} has the highest AUC on PhysInOne and Physion++, and on PhysInOne it is the only method that keeps some accuracy within 0.1\,s. On CLEVRER, whose objects rest on the floor from the first frame, the objects of $A^0$ and \ours{} settle onto it over the first frames, and these contacts count as false collisions. The video-only agent therefore has the highest AUC there, although \ours{} keeps its accuracy to the tightest tolerances.

\begin{table}[!htbp]
\centering
\footnotesize
{\renewcommand{\arraystretch}{1.25}%
\begin{tabular}{|l|c|c|c|c|c|c|}
\hline
& \multicolumn{5}{c|}{\textbf{Collision F1 with the ground, within}} & \\
\cline{2-6}
\textbf{Method} & \textbf{2\,s} & \textbf{1\,s} & \textbf{0.5\,s} & \textbf{0.25\,s} & \textbf{0.1\,s} & \textbf{AUC $\uparrow$} \\
\hline
\multicolumn{7}{|l|}{\textbf{CLEVRER}} \\
\hline
$A^0$, run once & 0.50 & 0.50 & 0.50 & 0.40 & 0.22 & 0.469 \\
\hline
Video-only agent & \textbf{0.67} & \textbf{0.67} & \textbf{0.67} & \textbf{0.50} & 0.40 & \textbf{0.611} \\
\hline
\ours{} & 0.50 & 0.50 & 0.50 & \textbf{0.50} & \textbf{0.50} & 0.490 \\
\hline
\multicolumn{7}{|l|}{\textbf{PhysInOne}} \\
\hline
$A^0$, run once & 0.33 & 0.33 & 0.19 & 0.03 & 0.00 & 0.265 \\
\hline
Video-only agent & 0.20 & 0.17 & 0.00 & 0.00 & 0.00 & 0.122 \\
\hline
w/o $\mathcal{A}$, structure & 0.37 & 0.29 & 0.16 & 0.10 & 0.00 & 0.254 \\
\hline
w/o $\mathcal{A}$ & 0.23 & 0.17 & 0.00 & 0.00 & 0.00 & 0.137 \\
\hline
w/o $\mathcal{E}$, $f$ & 0.45 & 0.39 & 0.29 & \underline{0.24} & 0.00 & 0.363 \\
\hline
w/o $f$ & \underline{0.50} & \underline{0.50} & \textbf{0.40} & 0.20 & 0.00 & 0.426 \\
\hline
w/o $\mathcal{E}$ & \textbf{0.52} & \textbf{0.52} & \underline{0.38} & 0.09 & 0.00 & \underline{0.435} \\
\hline
\ours{} & \textbf{0.52} & \textbf{0.52} & \textbf{0.40} & \textbf{0.26} & \textbf{0.23} & \textbf{0.440} \\
\hline
\multicolumn{7}{|l|}{\textbf{Physion++}} \\
\hline
$A^0$, run once & \textbf{0.67} & 0.44 & 0.40 & \textbf{0.40} & 0.00 & 0.485 \\
\hline
Video-only agent & \textbf{0.67} & \textbf{0.67} & 0.50 & \textbf{0.40} & 0.33 & 0.562 \\
\hline
\ours{} & \textbf{0.67} & \textbf{0.67} & \textbf{0.60} & \textbf{0.40} & \textbf{0.40} & \textbf{0.600} \\
\hline
\end{tabular}}

\caption{\textbf{Collision F1 with the ground counted,} within five timing tolerances, and the area under the curve of \cref{fig:contacts-ground} over 0 to 2\,s, as a share of the whole. Best in bold, runner-up underlined, within each dataset.}
\label{tab:contacts-ground}
\end{table}

\FloatBarrier

\clearpage
\subsection{Qualitative results}
\label{app:qualitative}

\begin{figure*}[!htbp]
\centering
\includegraphics[width=\textwidth]{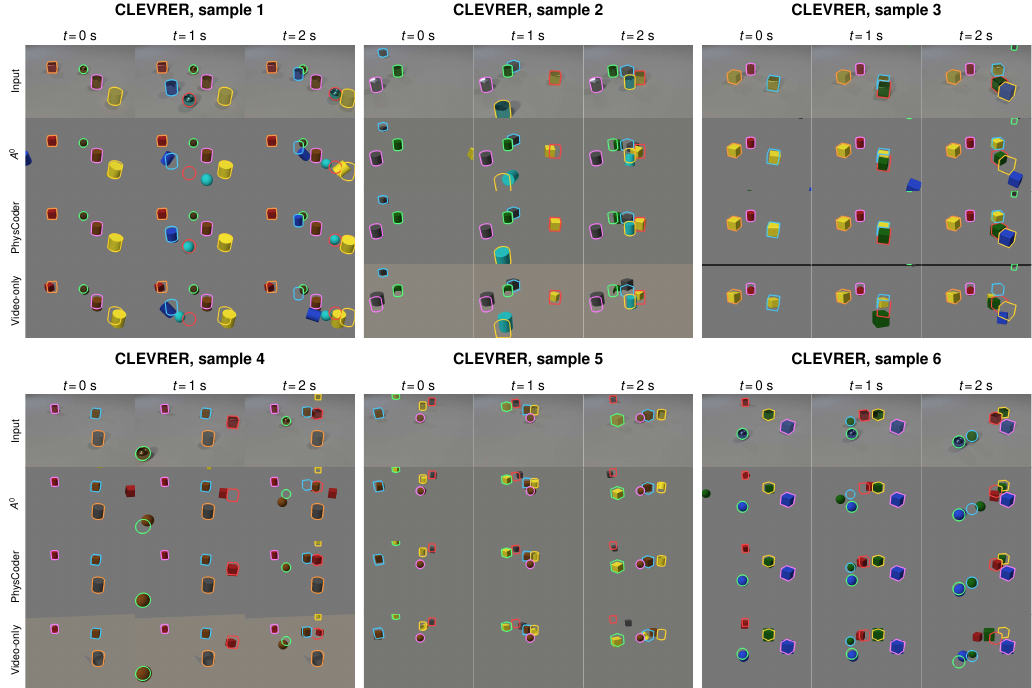}
\caption{\textbf{Further results on CLEVRER.}}
\label{fig:success-clevrer}
\label{fig:results-qualitative-other}
\end{figure*}

\begin{figure*}[!htbp]
\centering
\includegraphics[width=\textwidth]{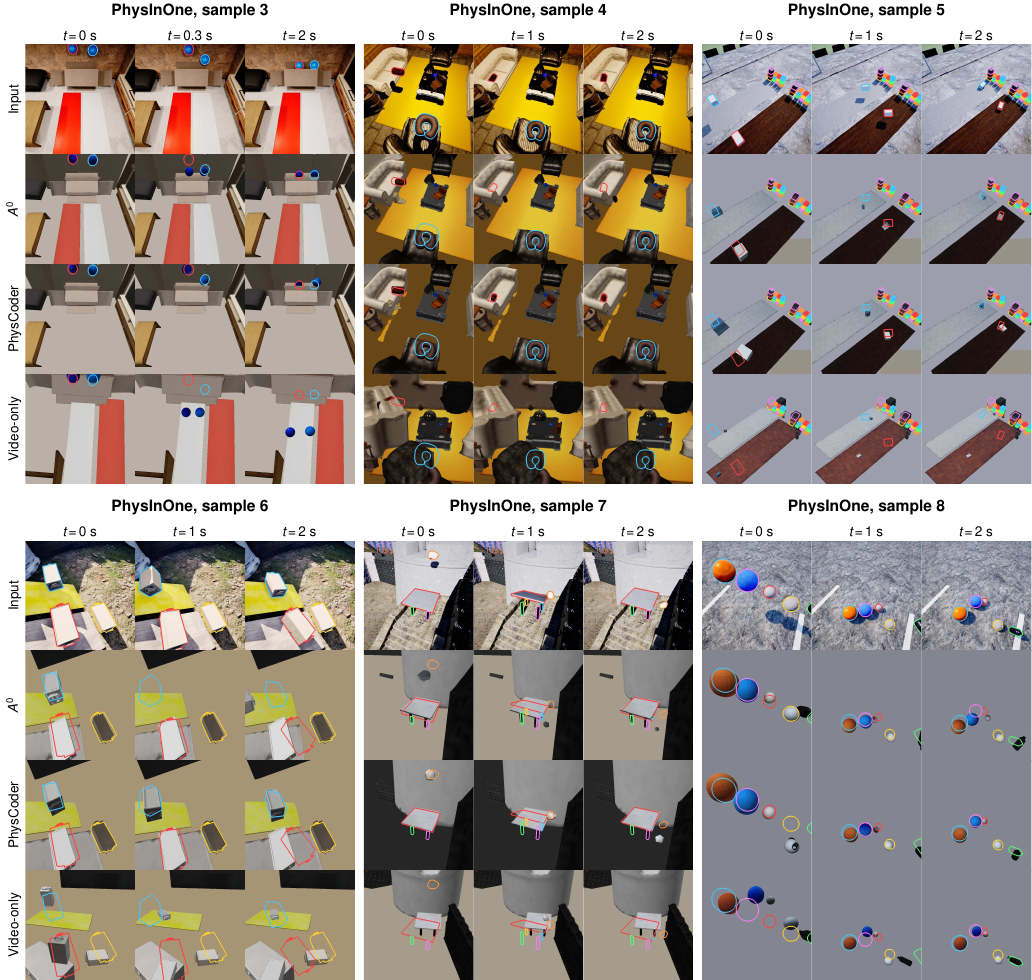}
\caption{\textbf{Further results on PhysInOne.}}
\label{fig:success-physinone}
\label{fig:full-overlay}
\end{figure*}

\begin{figure*}[!htbp]
\centering
\includegraphics[width=\textwidth]{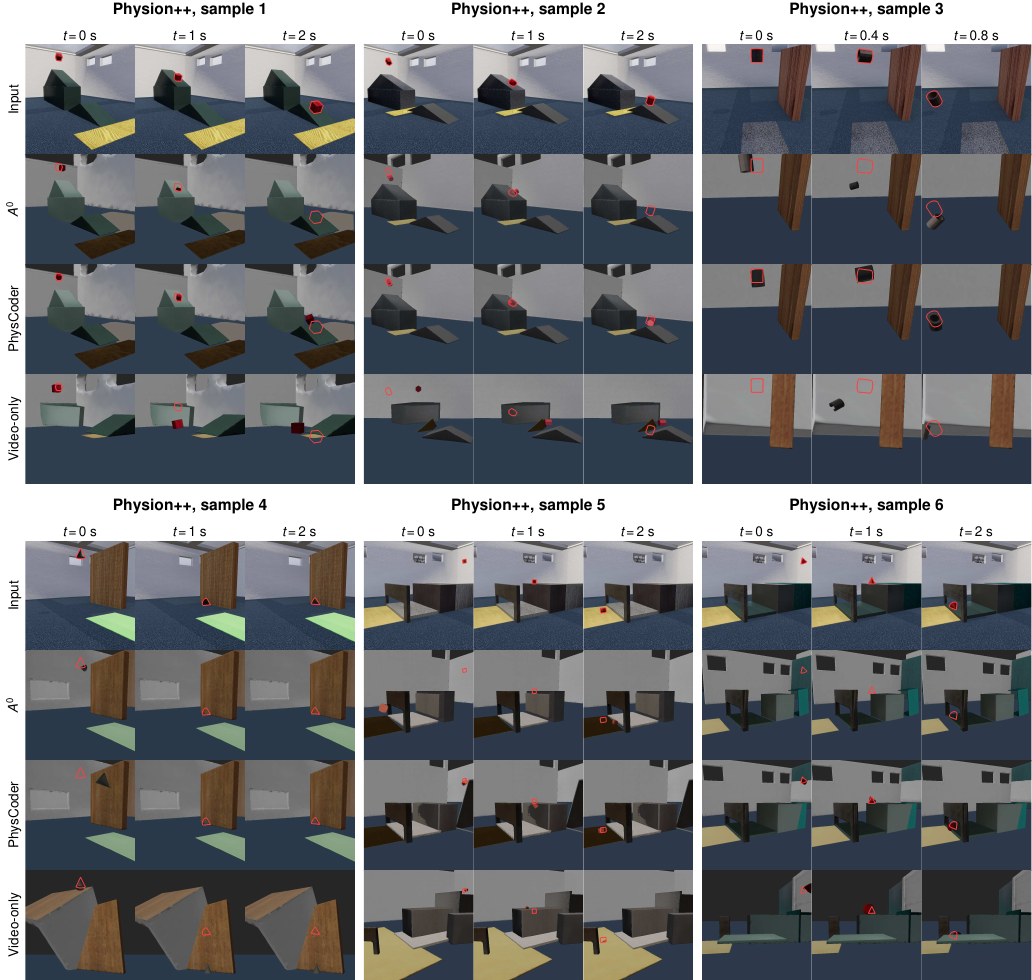}
\caption{\textbf{Further results on Physion++.}}
\label{fig:success-physionpp}
\end{figure*}

\Cref{fig:success-clevrer,fig:success-physinone,fig:success-physionpp} show further evaluation videos in the layout of \cref{fig:results-qualitative}: the input on top, then $A^0$, \ours{} and the video-only agent, each method's returned submission simulated from $t = 0$ and drawn through the camera, with the true moving objects outlined in every row. The videos are chosen among those where \ours{}'s mask IoU improves most on $A^0$'s; \cref{app:failures} shows failures.

\FloatBarrier

\subsection{Results with exact inputs}
\label{app:exact}

To separate the errors that come from the estimated inputs from those of the method itself, we run \ours{} again on the 100 evaluation videos with $\mathbf{Z}$ taken from the ground truth instead of estimated from the video. The masks, depth maps and cameras are the true ones, depth is in metres, and each object's mesh $\tilde{\mathcal{M}}^i$ is its true mesh. The method is unchanged: the same agent, harness, initial algorithm $A^0$ and library, with one 30-minute session per video. Only the description of $\mathbf{Z}$ in the agent's instructions changes, to say that it is exact and in metres.

\paragraph{Inputs.} The exact $\mathbf{Z}$ keeps the structure of the estimated one, so that the two differ only in accuracy:
\begin{itemize}
    \item \textit{\uline{Ground}}: the floor on CLEVRER and Physion++; on PhysInOne, the largest level static surface within 15\,cm of the lowest one;
    \item \textit{\uline{Static objects}}: every static object of the scene on Physion++, and on PhysInOne, every static object that covers at least 1\% of the frame. CLEVRER has none;
    \item \textit{\uline{Moving and static labels}}: an object is labelled dynamic if it moves more than 0.2 of its size from where it starts, the rule used for the front end's accuracy (\cref{app:features}), and static otherwise.
\end{itemize}

\paragraph{Results.} \Cref{tab:exact} compares the two inputs. With exact inputs, \ours{}'s median position error falls from 0.99 to 0.35 object sizes and its Chamfer distance from 0.56 to 0.17, while its mask IoU rises from 0.62 to 0.78. Per video, \ours{}'s position error is lower with exact inputs on 85 of the 100 videos. Most of \ours{}'s error on estimated inputs thus comes from $\mathbf{Z}$ rather than from the search. $A^0$ gains less, from 1.72 to 1.08. The agent's gain over $A^0$ is therefore larger with exact inputs: \ours{}'s median position error is a third of $A^0$'s, where it is 0.58 of it on estimated inputs. \Cref{app:failures} discusses the 19 videos on which \ours{}'s position error remains above one object size.

\begin{table}[!htbp]
\centering
\footnotesize
\resizebox{\linewidth}{!}{{\renewcommand{\arraystretch}{1.25}%
\begin{tabular}{|l|c|c|c|c|c|c|c|}
\hline
\textbf{Method, inputs} & \textbf{Pos. $\downarrow$} & \textbf{Depth $\downarrow$} & \textbf{Vel. $\downarrow$} & \textbf{Scale $\downarrow$} & \textbf{Chamfer $\downarrow$} & \textbf{Coll.\ F1 $\uparrow$} & \textbf{Mask IoU $\uparrow$} \\
\hline
\multicolumn{8}{|l|}{\textit{All}} \\
\hline
$A^0$, estimated & 1.72 & 0.78 & 2.65 & 0.119 & 1.13 & 0.50 & 0.44 \\
\hline
$A^0$, exact & 1.08 & 0.44 & 1.99 & 0.020 & 0.64 & 0.67 & 0.53 \\
\hline
\ours{}, estimated & 0.99 & 0.50 & 1.76 & 0.107 & 0.56 & 0.67 & 0.62 \\
\hline
\ours{}, exact & 0.35 & 0.16 & 1.05 & 0.007 & 0.17 & 0.67 & 0.78 \\
\hline
\multicolumn{8}{|l|}{\textit{CLEVRER}} \\
\hline
$A^0$, estimated & 1.80 & 0.84 & 1.85 & 0.061 & 1.14 & 0.67 & 0.48 \\
\hline
$A^0$, exact & 2.28 & 0.86 & 2.16 & 0.036 & 1.03 & 0.67 & 0.53 \\
\hline
\ours{}, estimated & 0.96 & 0.49 & 1.25 & 0.052 & 0.52 & 0.67 & 0.64 \\
\hline
\ours{}, exact & 0.38 & 0.19 & 0.73 & 0.009 & 0.17 & 0.80 & 0.82 \\
\hline
\multicolumn{8}{|l|}{\textit{Physion++}} \\
\hline
$A^0$, estimated & 2.26 & 0.34 & 3.90 & 0.153 & 1.63 & 0.58 & 0.26 \\
\hline
$A^0$, exact & 0.35 & 0.21 & 2.20 & 0.010 & 0.21 & 0.67 & 0.58 \\
\hline
\ours{}, estimated & 0.91 & 0.27 & 1.67 & 0.103 & 0.43 & 0.67 & 0.62 \\
\hline
\ours{}, exact & 0.18 & 0.07 & 1.18 & 0.003 & 0.14 & 0.93 & 0.78 \\
\hline
\multicolumn{8}{|l|}{\textit{PhysInOne}} \\
\hline
$A^0$, estimated & 1.64 & 0.62 & 4.43 & 0.220 & 1.12 & 0.17 & 0.37 \\
\hline
$A^0$, exact & 0.60 & 0.30 & 1.90 & 0.026 & 0.33 & 0.50 & 0.52 \\
\hline
\ours{}, estimated & 1.10 & 0.63 & 3.28 & 0.163 & 0.72 & 0.22 & 0.56 \\
\hline
\ours{}, exact & 0.35 & 0.20 & 1.74 & 0.016 & 0.25 & 0.67 & 0.66 \\
\hline
\end{tabular}}
}
\caption{\textbf{With exact inputs, \ours{}'s errors fall by about two thirds.} $A^0$ and \ours{} on the front end's estimated inputs (the runs of \cref{tab:baselines}) and on exact inputs, over all 100 evaluation videos and per dataset. Medians over the videos where a row has a result; collision F1 is over the videos with true collisions, a missing result counting 0. Units as in \cref{tab:baselines}.}
\label{tab:exact}
\end{table}

\FloatBarrier

\subsection{Analysis of failures}
\label{app:failures}

\begin{figure}[!htbp]
\centering
\includegraphics[width=0.5\linewidth]{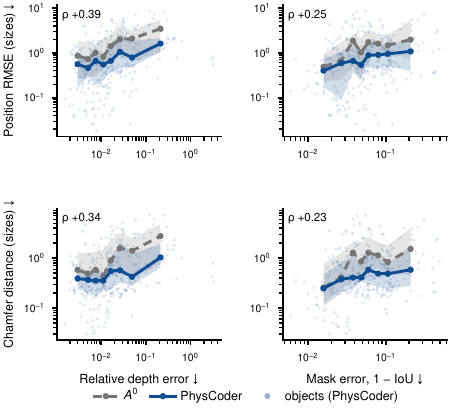}
\caption{\textbf{Error grows with the error of the inputs.} Per true moving object, position RMSE and Chamfer distance against the relative error of the estimated depth and the mask error of the front end, as medians over bins with the middle 50\% shaded; $\rho$ is \ours{}'s Spearman correlation.}
\label{fig:input-output}
\end{figure}

\begin{figure*}[!htbp]
\centering
\includegraphics[width=\textwidth]{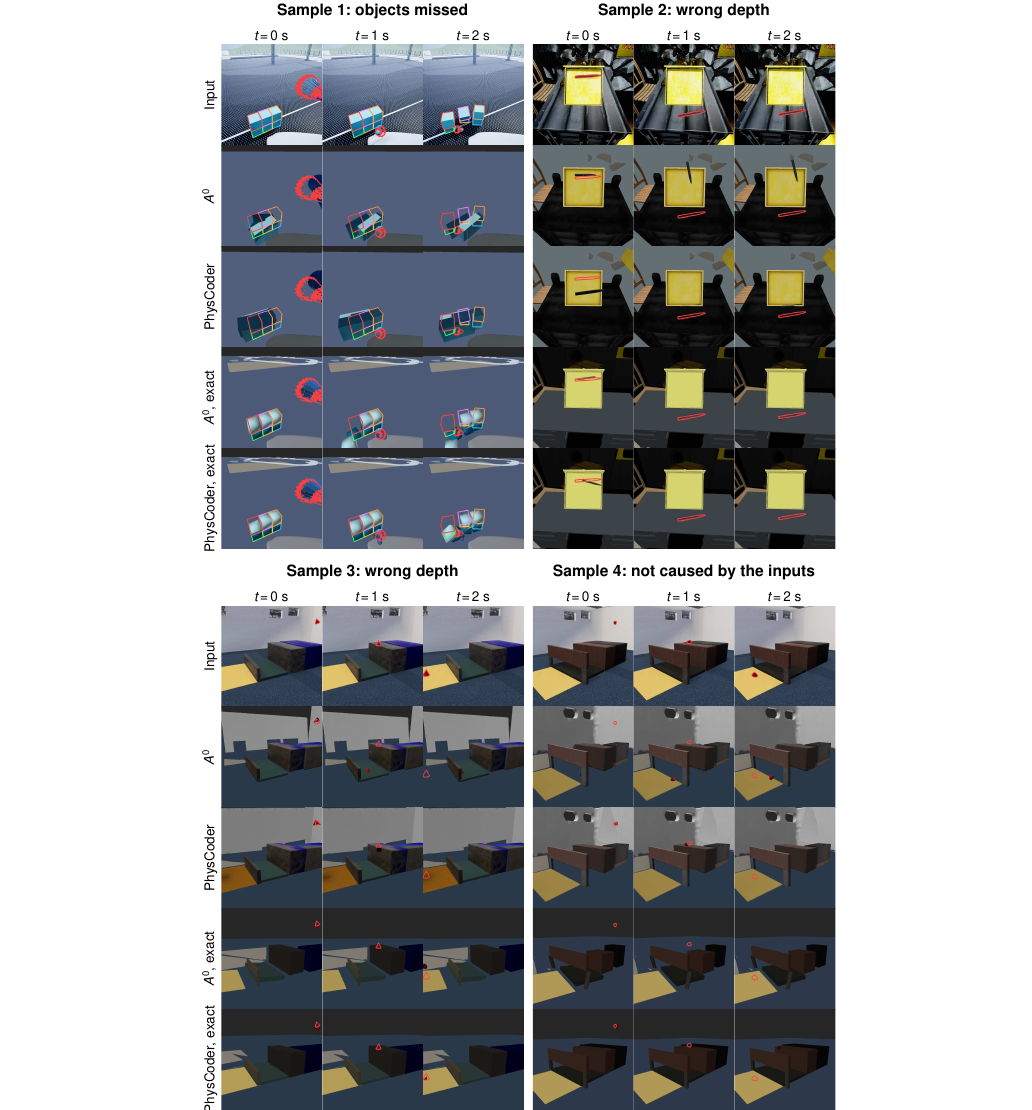}
\caption{\textbf{Failures by cause, on estimated and on exact inputs.} Each sample is titled with its cause; the last two rows rerun $A^0$ and \ours{} with exact inputs. In sample 1 (PhysInOne), the front end finds a stack of six boxes as three blocks, which stay together; with exact inputs, each box is found. In sample 2 (PhysInOne), the estimated depth makes the falling knife rise, and \ours{}'s knife leaves the view by 1\,s; with exact inputs, it lies inside its outline on the table, where it is dark on dark. In sample 3 (Physion++), the cone's depth is off by about three object sizes, and it never reaches the mat; with exact inputs, it rolls off the box onto the mat. In sample 4 (Physion++), the target stays on the box instead of dropping onto the mat, on exact inputs too.}
\label{fig:failures-inputs}
\end{figure*}

\begin{figure*}[!htbp]
\centering
\includegraphics[width=\textwidth]{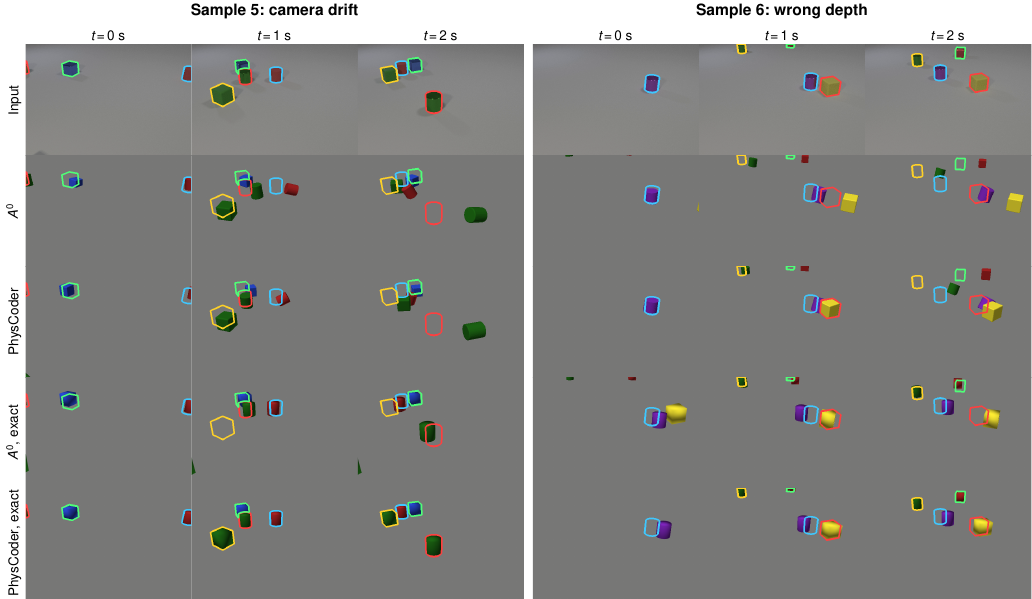}
\caption{\textbf{Failures by cause on CLEVRER.} In sample 5, the estimated camera turns by $9^\circ$ over the clip, and after its collision the cylinder in the red outline ends far to the right for $A^0$ and \ours{}. In sample 6, two objects' depth is off by about one object size, and \ours{}'s yellow cube pushes the purple cylinder along, which in the video stays put. With exact inputs, \ours{} keeps every object on its outline in both.}
\label{fig:failures-camera}
\end{figure*}

Much of \ours{}'s error comes from its inputs: with exact inputs, its median position error falls to about a third (\cref{app:exact}). Per object, its error also grows with the error of the estimated depth and masks (\cref{fig:input-output}), with Spearman's $\rho$ of 0.39 and 0.25 for position. We examined the 25 videos on which \ours{} fails most visibly, through their renders, metrics and session transcripts. Five causes recur:
\begin{itemize}
    \item \textit{\uline{Objects missed or held still}}: the front end misses stacks of similar objects and thin objects, as in 8 of the 12 PhysInOne videos, and its motion classification marks as static objects that move only a little. The agent cannot recover either. In sample 1 of \cref{fig:failures-inputs}, a stack of six boxes is found as three blocks;
    \item \textit{\uline{Wrong depth}}: the depth under an object is missing or far off in 6 videos. In sample 2, it makes a falling knife rise by 0.3\,m, a path no simulation can follow, and in samples 3 and 6, objects' depth is off by one to three object sizes;
    \item \textit{\uline{World scale}}: $A^0$ takes the world's scale from free falls, and rolling objects taken for falls, or real falls it rejects, leave the scale wrong in 6 videos;
    \item \textit{\uline{Camera drift}}: CLEVRER's camera is still, but the estimated cameras turn by up to $19^\circ$ over a clip, and drift goes with lower mask IoU (Spearman's $\rho = -0.49$), as in sample 5 of \cref{fig:failures-camera};
    \item \textit{\uline{Interpenetration}}: under estimated depth, objects start a median of 0.38 of their scale inside the fitted ground. $A^0$'s joint refinement removes this mostly by shrinking them, which lowers mask IoU in 88 of 100 runs.
\end{itemize}
In each of these samples, \ours{} follows the true objects closely once given exact inputs (the last two rows of \cref{fig:failures-inputs,fig:failures-camera}).

\paragraph{With exact inputs.} The input errors disappear, and 19 videos keep a position error above one object size. Nine are Physion++ scenes with platforms, where $A^0$ misplaces at least one platform. In sample 4 of \cref{fig:failures-inputs}, one of these, the target stays on the box instead of dropping onto the mat; we have not tested whether the simulator or the search is at fault. On PhysInOne, $A^0$ misplaces large static objects that are only partly in view, such as houses and walls, and the agent tends to move them out of view rather than correct them.

\FloatBarrier

\subsection{What the agent changes}
\label{app:agent}

In the 25 sessions of \cref{app:failures}, the agent's most common changes were:
\begin{itemize}
    \item \textit{\uline{Contact constraints}} (18 sessions): seating objects on the ground, which corrects their depth and scale where the estimated depth is wrong;
    \item \textit{\uline{Skipping the joint refinement}} (13 sessions), or weakening it;
    \item \textit{\uline{World scale}} (6 sessions): for example, a stricter free-fall test;
    \item \textit{\uline{Staged dynamics fits}}: fitting objects or phases of the motion one at a time before a joint fit;
    \item \textit{\uline{New steps}}: for example, fitting a support that no mask covers as a slab (PhysInOne 31).
\end{itemize}

\subsection{An example session}
\label{app:example-session}

\begin{figure}[h]
\centering
\includegraphics[width=0.75\textwidth]{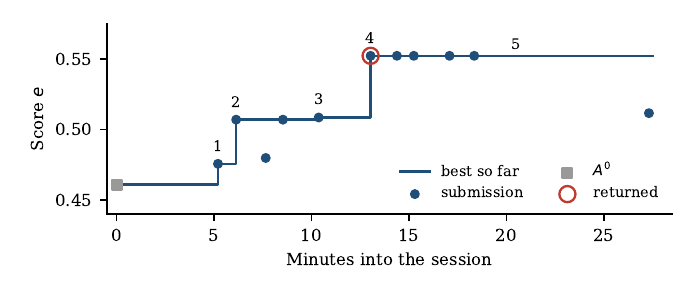}
\caption{\textbf{The score of every submission in the example session} on PhysInOne 10, with the best so far. The numbers mark the episodes of \cref{tab:example-session}, and the circle the submission the harness returns.}
\label{fig:example-session}
\end{figure}

\Cref{fig:example-session,tab:example-session} follow the session of \ours{} on PhysInOne 10, sample 1 of \cref{fig:results-qualitative}, in which a ball and a bottle hit a tilted slab and roll off its edge. $A^0$ scores 0.461. The agent first reads the feedback table, which shows that the two moving objects are the problem: ``The two moving bodies o6/o7 are the big losses (IoU 0.04/0.0).'' It then follows the diagnostics back through the algorithm to the first step that fails: ``o7's very first step (scale.search) already fails: IoU 0, depth nan.'' The registration's images show the fitted mesh drawn nowhere near the object's mask, so the agent declares from the frames where each object touches the ground, and contact rescaling (\cref{app:methods}) sets their scales instead. The next run's diagnostics show that this worked, but also that a later step undoes it: ``Contact anchors worked (track o7: 0$\rightarrow$0.74!) but \texttt{vis\_ref\_glob.refine} wrecks the moving bodies (0.74$\rightarrow$0.18).'' The agent then keeps, for each moving object, whichever of the tracked and the refined poses fits better. Later it writes new code, which runs several dynamics fits and keeps the one whose rendering best matches the masks, after finding that a fit with a lower loss scored worse. The agent ends the session after 27 minutes, and the harness returns its best submission, at 0.552.

\begin{table}[h]
\centering
\small
{\renewcommand{\arraystretch}{1.25}%
\begin{tabularx}{\textwidth}{|l|X|X|l|}
\hline
\textbf{Minutes} & \textbf{What the agent read} & \textbf{What it changed} & \textbf{$e$} \\
\hline
0--5.2 & The feedback table: the two moving objects have IoU 0.04 and 0. The registration's diagnostics: the bottle's fit has IoU 0 and fails its acceptance test even with more restarts, and its images show the fitted mesh drawn nowhere near the mask. & Declares that the ball touches the ground at frame 15 and the bottle at frame 25, read from the frames. & 0.476 \\
\hline
5.2--6.1 & Tracking now fits the bottle with IoU 0.74, but the joint refinement lowers the moving objects' IoU to 0.18 and 0.12. & Keeps, for each moving object, whichever of the tracked and the refined poses fits better, and raises the weight of the dynamics fit's pose term. & 0.507 \\
\hline
6.1--10.4 & A two-stage dynamics fit reaches a lower loss but a lower score. & Writes code that runs several dynamics fits and keeps the one whose rendering best matches the masks, fixes a bug in it, and adds rolling friction to the searched materials. & 0.480, 0.507, 0.509 \\
\hline
10.4--13.0 & The poses tracked in the last frames, where the objects are barely visible, have IoU 0, yet they pull the dynamics fit. & Leaves those frames out of the dynamics fit's pose targets, and adds a longer search. & 0.552 \\
\hline
13.0--27.3 & The scores of further candidates. & Adds more candidate fits, and anchors the ball at frame 1 instead, which it reverts. None does better. & 0.512--0.552 \\
\hline
\end{tabularx}}
\caption{\textbf{The episodes of the example session} on PhysInOne 10: what the agent read, what it changed, and the scores of the resulting submissions.}
\label{tab:example-session}
\end{table}
\FloatBarrier

\section{Contemporaneous work}
\label{app:related}

Agentic RSR~\cite{li2026agenticrsr} has a coding agent rebuild a robot workspace in MuJoCo from video, recovering metric scale from the known robot model and refining the scene from visual feedback. 4DCodeBench~\cite{shen2026fourdcodebench} benchmarks coding agents that reconstruct a video as a self-contained program. Across eighteen models, it finds that dynamics are reconstructed consistently worse than appearance and static geometry, and that most solutions script the motion analytically rather than simulating it. Like the agents of \cref{sec:related}, both write programs that describe the scene, whereas our work places its emphasis on the method that reconstructs the scene from the video. Some of the methods of \cref{sec:related} rely on information that a monocular video does not provide. Agentic Real2Sim~\cite{agenticreal2sim}, for instance, takes its geometry from stereo depth and camera calibration and the robot's motion from its recorded trajectories. Moreover, in these pipelines the language model does not change the algorithm. Agentic Real2Sim sets the physical parameters from a VLM's priors rather than fitting them to the video, and in PhysMind~\cite{yang2026physmind} a VLM calls the segmentation, mesh reconstruction and tracking models, but always in the same order. Finally, AgentSTAR~\cite{mazur2026agentstar}, which has a VLM bound the search regions of a gradient-free pose optimiser, shows in its ablations that removing either the numerical tools or the VLM's guidance substantially increases tracking error. This is consistent with our design, in which the agent leaves every scene value to numerical methods.

\section{Agent harness and model serving}
\label{app:harness}

\paragraph{Sessions.} Each session runs Claude Code (version 2.1.318) as the agent $\pi$, in a sandbox made for the video. The sandbox holds the method as a git repository of its own, with the initial algorithm $A^0$ and the library of \cref{app:pipeline}, a document of the interface to $F$, $R$, $E$ and $\mathbf{Z}$, and the instructions the agent reads first, \texttt{program.md}. The agent may edit only the algorithm and the library, and runs $A^k$ with one fixed command, which stops a run after 30 minutes. Every run that reaches the end of $A^k$ is a submission, scored at once by $E$, and its record, with the inputs, outputs and diagnostics of every step, stays readable for the rest of the session. Before the session starts, the harness runs $A^0$ once and submits its result, so that the agent starts from a scored reconstruction. The session itself starts with a single instruction, ``Read program.md and follow it: do the setup, then improve the scene until the time is up.'' It ends after 30 minutes of wall-clock time, and the harness then returns the submission with the highest score $e$, without running anything again.

\paragraph{Tools and isolation.} The agent has four of Claude Code's tools, which run shell commands and read, edit and write files. Web access, skills, slash commands and external tool servers are turned off. Each session runs in a bubblewrap jail, which shows the agent only its sandbox, the low-level features of its video, the Python environment and Claude Code itself, so that it cannot see other videos, other sessions or the ground truth. After every tool call, a hook shows the agent the time used, the time left and its best submission so far.

\paragraph{Model and serving.} The agent's model is Qwen3.8 Flash-Next~\cite{qiu2026qwen38next} in its FP8 release, at medium reasoning effort. We serve it with vLLM 0.33\suppcite{kwon2023efficient} and point Claude Code at vLLM's Anthropic-compatible endpoint, mapping every model tier that Claude Code uses to this model, so that the whole session runs on it. vLLM serves the model on two GPUs with tensor and expert parallelism, a context of 262,144 tokens, an FP8 key-value cache, prefix caching, and speculative decoding of three tokens with the model's multi-token prediction head, and parses tool calls with its \texttt{qwen3\_coder} parser. The chat template is Qwen's own with one change. Claude Code sends the clock as a system message after each tool result, whereas the original template accepts system messages only at the start of a conversation, so vLLM would merge all of them into the opening system prompt, far from the turns they belong to. Our template instead renders each where it occurs.

\paragraph{Hardware.} Each run uses two NVIDIA GH200 superchips.

\paragraph{Video-only baseline.} The video-only baseline runs in the same harness, with the same model, tools, jail and time limits. Its sandbox holds the frames and the meshes instead of $\mathbf{Z}$ and the library, and no result of $A^0$ is submitted for it.

\paragraph{Released code.} The code, at \url{https://github.com/davidfox-66/PhysCoder} and linked from the project page, contains the harness, the scripts that set up the environments and serve the model with the settings above, and the chat template.

\end{document}